\pdfoutput=1

\documentclass[english,11pt]{article}
\input{macros}

\definecolor{burgundy}{RGB}{128,0,32}
\lstdefinestyle{gdbox}{basicstyle=\ttfamily\footnotesize, columns=fullflexible, keepspaces=true,
  breaklines=true, breakatwhitespace=true, breakindent=0pt, showstringspaces=false, upquote=true,
  aboveskip=0pt, belowskip=0pt}

\usepackage{soul}
\AtBeginDocument{
    \setlength{\abovedisplayskip}{6pt plus 1pt minus 1pt}
    \setlength{\belowdisplayskip}{6pt plus 1pt minus 1pt}
    \setlength{\abovedisplayshortskip}{0pt plus 1pt}
    \setlength{\belowdisplayshortskip}{3pt plus 1pt minus 1pt}
    \setlength{\jot}{2pt}
}

\begin{document}

\title{Aligning LLMs with Human Response Distributions via Energy Score Post-Training}

\author{
    Yu-Shiou Willy Lin\textsuperscript{1}
    \qquad
    Kaizheng Wang\textsuperscript{1,2}
    \\[0.3em]
    Yaqi Duan\textsuperscript{3}
    \qquad
    Garud Iyengar\textsuperscript{1,2}
    \\[0.8em]
    {\small \textsuperscript{1}Department of Industrial Engineering
    and Operations Research, Columbia University}\\
    {\small \textsuperscript{2}Data Science Institute,
    Columbia University}\\
    {\small \textsuperscript{3}Department of Technology,
    Operations and Statistics, Stern School of Business,
    New York University}
}

\date{}

\maketitle

\begin{abstract}

Large language models (LLMs) are increasingly used as synthetic stand-ins for human populations in market research, survey simulation, and social experiments. However, these LLM-based digital twins cannot reproduce the variation seen in human responses when the same prompt is repeated;
instead their responses are concentrated on a few answers. We propose Energy Score POst-Training (ESPOT) to fine-tune LLMs to match the distribution of human responses to open-ended questions. The energy score balances the fidelity to human responses with diversity of responses so that LLM responses don't collapse into a narrow range. Moreover, the energy score uses only human reviews and LLM-generated samples and requires neither density estimation nor a separately trained reward model. By aligning subsets of responses (e.g. rating vs review)
separately, ESPOT allows plentiful incomplete records to be used together with scarce complete responses to fine-tune the LLM response. To demonstrate its effectiveness, we  test  ESPOT on the Goodreads book reviews dataset. Relative to supervised fine-tuning, ESPOT reduces the energy score between the distributions of LLM and human reviews by 11.2\% when training and evaluation use the same text encoder and by 7.7--8.4\% when they use different encoders.
Additionally, when ratings are abundant but written reviews are scarce, using supervised fine-tuning alone on both the incomplete and complete data sets can push the LLM review distribution further from human review distribution, 
whereas ESPOT continues to improve alignment. ESPOT also reduces discrepancies in review length and sentiment by 5.1\% and 6.5\%, respectively, even though  neither of these metrics are directly targeted while training. These results show that ESPOT training improves the faithfulness of a LLM digital twin to human responses. 
\end{abstract}


\section{Introduction}\label{sec:intro}
Businesses and social scientists have explored using large language models
(LLMs) as digital twins for human populations -- for generating ``silicon
samples'' to be used for
product research, social science experiments, and agent-based modeling. Although individual responses from an LLM appear to be coherent and human-like, the distribution of LLM responses is not a reliable surrogate for the population of human responses.
LLMs 
underrepresent human variation in both categorical survey
responses~\citep{santurkar2023opinions,xie2026statistical} and open-ended
generation~\citep{jiang2026artificial}, a problem that preference-based
post-training can exacerbate through mode
collapse~\citep{casper2023open}. Reproducing population-level variation is
particularly challenging for open-ended responses, where diversity in meaning and expression is not as simple as frequencies over predefined answer categories. Our central question is as follows:  

\begin{center}
\begin{minipage}{.95\linewidth}
\centering
\emph{How can one fine-tune an LLM to ensure that   individual open-ended responses to a particular prompt collectively reflect the variation observed in the human responses for the same prompt?}
\end{minipage}
\end{center}

In addition, we want our proposed method to be able to use incomplete or partially observed data to align the distribution of selected characteristics of the LLM response. 
For example, products often receive many ratings but relatively few of these are accompanied with written reviews. Rather than restricting training to only (rating,review) pairs, we want the method to use all available ratings to match rating frequencies, while using the smaller collection of written reviews
to align review content through text embeddings. The available texts can
also support matching specific characteristics, such as response length,
sentiment, or emotion. Rating-only feedback can therefore supplement
scarce textual supervision while the model continues to generate complete
responses containing both a rating and a review. 

We propose Energy Score POst-Training (ESPOT), a method for fine-tuning generative models using policy-gradient updates based on
  the energy score~\citep{GRa07}. For each prompt, ESPOT generates multiple responses, and compares user-selected 
  characteristics of the responses with one
  another and with the corresponding
  characteristics of the available human responses.
  Repeated responses to the same prompt help in collectively approximating 
  the variation and relative frequencies observed in the target human
  population, and the energy score objective balances proximity to human observations with variation among generated responses.
  We are able to allow any characteristics that can be computed from the output of the
  generative model, since 
  ESPOT only requires 
  samples. Furthermore, we allow human records to be incomplete, or
  partially observed in the sense that certain characteristics may not be
  observable in a particular human response. 
  ESPOT guides model updates by combining feedback 
  from all the user selected characteristics. 
Figure~\ref{fig:EDiPT_intro} illustrates our approach in the
product-review setting, where ESPOT generates multiple rating--review
pairs for each product description prompt and compares their user-selected
characteristics, such as ratings, review content, length, sentiment, and
emotion, with those observed in potentially incomplete human
responses. Our contributions are as follows:

\begin{figure}[t]
    \centering
    \includegraphics[width=1\linewidth]{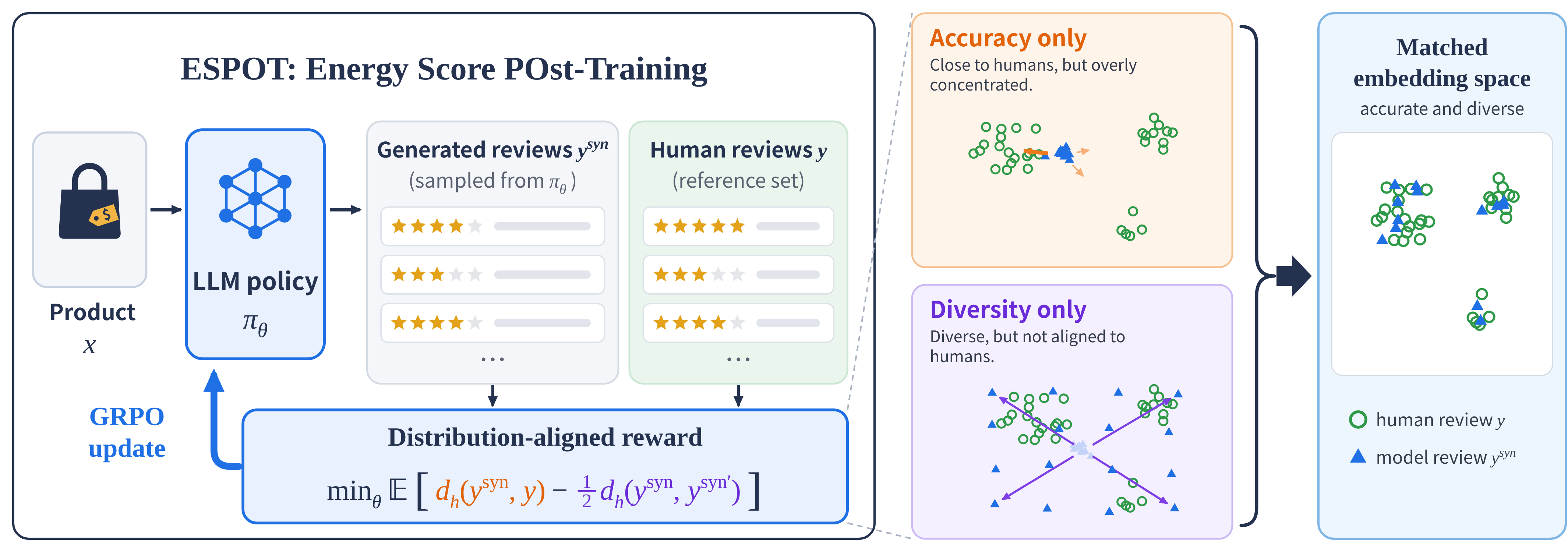}
    \caption{Overview of Energy Score POst-Training (ESPOT).}
    \label{fig:EDiPT_intro}
\end{figure}

\begin{itemize}
    \item \textbf{Distributional post-training for open-ended human-response generation.}
    ESPOT can be used to fine-tune LLMs to ensure that user selected
    characteristics of LLM generated individual responses 
    collectively match prompt-conditional human response distributions.
  The post-training is based on  
  individual 
  response-level feedback from an energy-score objective, and updates are implemented using Group Relative Policy Optimization (GRPO), without the need to have a separately trained reward model or value-function critic.

\item \textbf{Learning from incomplete human responses.}
  Human responses are often only partially observed, with some
  characteristics (e.g. ratings) recorded far more often than others
  (e.g. reviews). ESPOT lets each
  record supervise only the characteristics it reveals, so partially
  observed responses can supplement scarce complete ones while the model
  still generates complete responses. Empirically, this allows ESPOT to
  benefit from abundant partial feedback, whereas Supervised Fine-tuning
  (SFT) trained on the same records can drift further from the human
  distribution. 
\end{itemize}

\paragraph{Code and model availability}
The code for reproducing our experiments is available on \href{https://github.com/yushiouwillylin/espot}{GitHub}, the fine-tuned model checkpoints are available on
\href{https://huggingface.co/Willy719/espot-goodreads-qwen2.5-3b-lora}{Hugging Face - Checkpoints}, and the evaluation results are available on \href{https://huggingface.co/datasets/Willy719/espot-goodreads-results}{Hugging Face - Results}.

\paragraph{Outline}
We conclude this section by reviewing related literature and introducing notation. Section~\ref{sec:setup} formalizes the distributional alignment problem. Section~\ref{sec:ESPOT_algorithm} develops ESPOT, including its response-level advantages, unbiased estimation, and implementation through GRPO. Section~\ref{sec:goodread_experiment} evaluates the method using the Goodreads review dataset. Finally, Section~\ref{sec:discussion} discusses limitations and directions for future research. 

\paragraph{Related Work}
A growing body of work has explored LLMs as synthetic respondents and
potential digital twins of human populations~\citep{ArgyleEtAl2023,
  park2023generative}. However, coherent individual responses do not guarantee population-level fidelity: LLM
generated samples
have been shown to
underrepresent human variation, distort subgroup differences,
or miss the diversity of open-ended responses
\citep{bisbee2024synthetic,xu2025echoes,ma2025algorithmic}. 
In order to mitigate these issues, several 
methods 
fine-tune
LLMs 
against \emph{distributions} of observed survey
responses 
\citep{ZKa21,CLA25,
  KWP25,KRC25}. 
For example, 
\citet{SJM25} minimize the forward
Kullback-Leibler (KL) divergence between the human distribution and the
model probabilities over a finite set of 
response
options in a survey. Note that such an approach will not work for
open-ended responses, e.g. product reviews. 
We share the goal
of learning human response distributions, but ESPOT works directly with prompt-specific samples of human responses rather than requiring their distribution to be specified.

Our objective builds on proper scoring rules, in particular, the energy
score~\citep{GRa07}. Maximizing the expected score minimizes the expected
energy distance between model and human 
prompt-conditional
distributions. For each prompt, this discrepancy is zero exactly when the
distributions match~\citep{SRi04,SRi13,Lyo13} and is
equivalent, up to a constant factor, to squared maximum mean discrepancy
(MMD) under a corresponding distance-induced kernel. A further advantage
is that the score can be estimated directly from human observations and
fresh model samples using pairwise distances -- 
one does not have to estimate any 
densities~\citep{CJS24}. 
There is related
work 
on training
generative models using
MMD-based losses by differentiating through the generated
samples~\citep{RZL16,LCC17,HDT25}. In independent work,
\citet{diamant2026kcgm} develop MMD-based fine-tuning using score-function
gradients, with a kernel formulation equivalent to our population
objective. Our work instead focuses on fine-tuning LLMs to match empirical
human response distributions in open-ended generation and provides a
reinforcement-learning algorithm for this task. 

Our work also draws on reinforcement-learning methods used in LLM
post-training to optimize such objectives through generated responses. In
preference-based reinforcement learning from human feedback (RLHF), human
comparisons are used to learn a reward model, which then guides policy
optimization~\citep{CLBMLA2017,ZSWBRACI2019,ouyang2022training}. Proximal
policy optimization (PPO) and GRPO provide related optimization machinery,
but our feedback targets population response frequencies rather than
preferences over individual outputs~\citep{SWD17,SWZ24}. Recent work also
applies reinforcement learning directly to distributional
objectives. \citet{mohri2026generalized} develop a theoretical game-based
framework and reward estimators for distributional objectives. Their study
emphasizes theoretical foundations for a broad class of distributional
objectives and does not include an empirical evaluation, while our work
uses human and generated samples to reproduce prompt-specific human
response distributions in open-ended generation and empirically evaluates
the resulting alignment. On the other hand,
\citet{kulkarni2026mad} directly match generated
categorical frequencies to a specified target distribution. Its squared-$L_2$ objective coincides with our energy formulation when the
answers are categorical, whereas we focus on open-ended human responses. 

\paragraph{Notation}
For a positive integer $n$, let $[n]=\{1,\ldots,n\}$. We write $|A|$ for
the cardinality of a finite set $A$ and $\mathbf{1}\{\cdot\}$ for the
indicator function. The notation $\|\cdot\|_2$ denotes the Euclidean norm,
while $\langle \cdot, \cdot \rangle_{\HH}$ and $\|\cdot\|_{\HH}$ denote
the inner product and norm on a Hilbert space $\HH$. We use $\EE$ for
expectation and $\Law(U)$ for the distribution of a random variable
$U$. For $U\sim\mu$, the pushforward $f_{\#}\mu$ is the distribution of
$f(U)$. Throughout, we write $\prompt \in \mathcal X$ for a prompt, $y \in
\mathcal Y$ for a complete human response, and $\synoutput \in \mathcal Y$
for a model-generated response. A fixed postprocessing map
$\postprocessing$ produces the processed answers $\answer =
\postprocessing(y)$, and $\synanswer = \postprocessing(\synoutput).$ We
assume that $\postprocessing$ is measurable and that all response
distributions considered have finite first moments under
$\postprocessing$, i.e.,
$\EE_{U\sim\mu}\|\postprocessing(U)\|_{\HH}<\infty$ for each such
distribution $\mu$.

\section{Problem Setup}\label{sec:setup}
\subsection{A Motivating Example}
Consider an online retailer conducting market research through customer
reviews and ratings. To assess a new product, the retailer could collect
feedback through a pilot study or draw on reviews of existing
products. Advances in LLMs offer an alternative approach: adopting LLM to
construct a digital twin of the customer population, capable of generating
open-ended reviews and associated ratings for new products. However, base
LLMs are often reported to generate overly homogeneous responses,
concentrating on a few common opinions while overlooking other
viewpoints. Even when individual reviews seem realistic, the repeatedly
sampled generated population may underrepresent the diversity in customer
opinions, limiting its usefulness for market research.  

\begin{figure}[t!]
    \centering
    \begin{subfigure}[b]{0.48\linewidth}
        \centering
        \includegraphics[width=\linewidth]{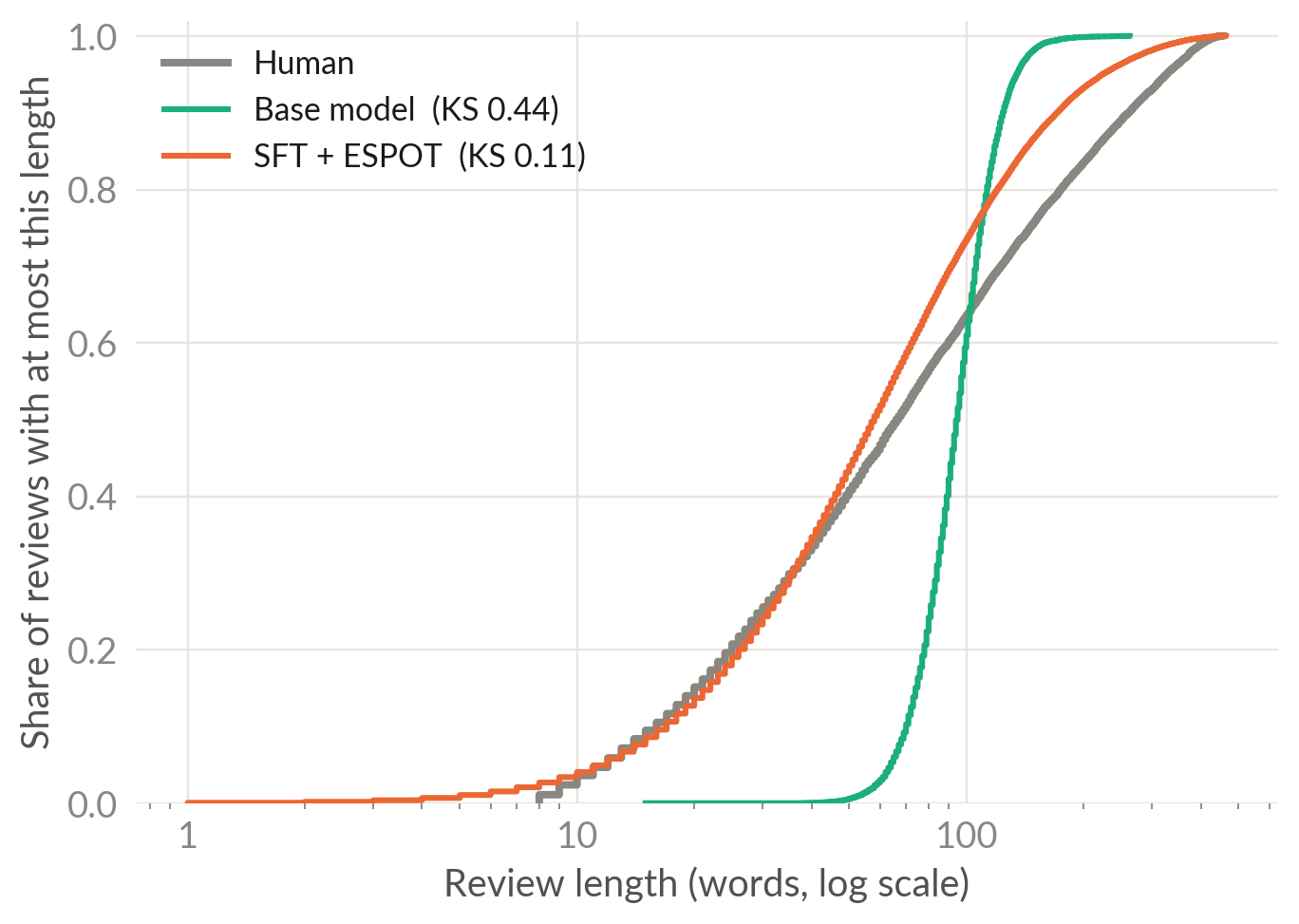}
        \caption{Empirical cumulative distribution functions (CDFs) of review length (log-scale axis). The Kolmogorov--Smirnov (KS) distance is the largest vertical gap between each model's CDF and the human CDF.}
        \label{fig:length_cdf}
    \end{subfigure}
    \hfill
    \begin{subfigure}[b]{0.48\linewidth}
        \centering
        \includegraphics[width=\linewidth]{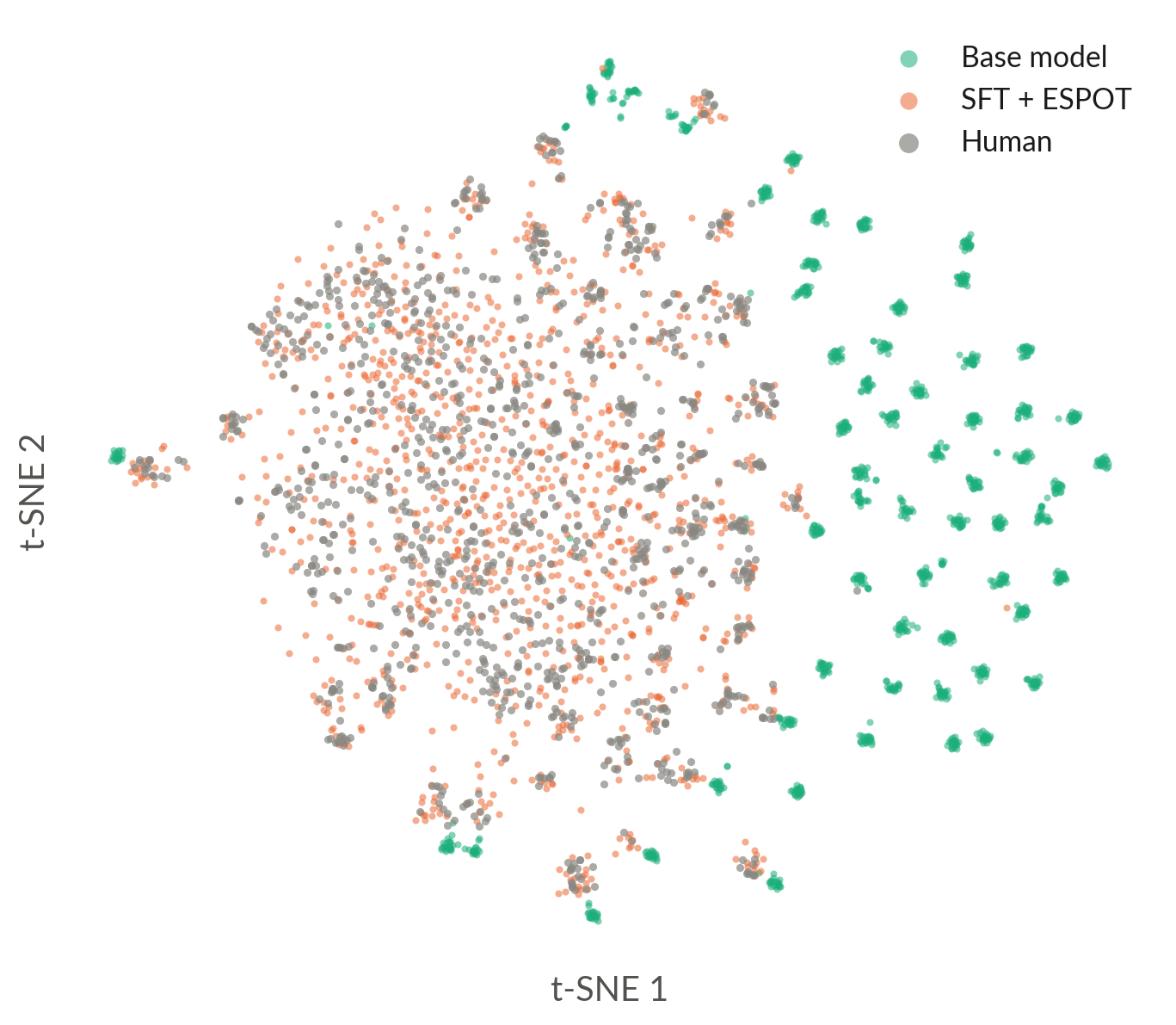}
        \caption{t-SNE of review embeddings for the same books.}
        \label{fig:tsne}
    \end{subfigure}
    \caption{Human vs.\ generated Goodreads reviews of held-out books. The base model's reviews differ from human reviews both in length (a) and in content (b); after fine-tuning, the generated reviews largely overlap with the human ones.}
    \label{fig:illustration}
\end{figure}

In Figure~\ref{fig:illustration}, we compare the embeddings
of human reviews from the Goodreads dataset~\citep{WMNM19}
with those of reviews generated by the base Qwen2.5-3B-Instruct
model and by the same model after post-training with ESPOT. We use 20 reviews per book for 60 randomly selected books.
The base model departs from the human
reviews in two ways. First, its review lengths are concentrated between
roughly $50$ and $100$ words, whereas human reviews range from a few words to
several hundred (Figure~\ref{fig:length_cdf}). Second, the two-dimensional
visualization of review embeddings shows substantial separation between
human and base-model reviews (Figure~\ref{fig:tsne}). Together, these
observations reveal a mismatch in both the variability of review length
and the distribution of the  review 
embeddings. The mis-alignment of the pooled distribution clearly implies
that the book-conditional distribution is misaligned for some books. We return a more detailed examination of the prompt-conditional distribution in Section~\ref{sec:exp_results}.

These discrepancies motivate fine-tuning an LLM so that the distribution of its prompt-conditional responses  
is close to the human response distribution. 
We assess this agreement through the distributions of selected
response characteristics, e.g. the review length and the embeddings of the
review text. 
Figure~\ref{fig:illustration} illustrates the intended
improvement: our fine-tuned model (labeled SFT + ESPOT) shows closer
agreement with human reviews than the base model in both the review-length
distribution and the embedding visualization. We next formalize the
responses, their selected characteristics, and the resulting
distributional target. 

\subsection{Human Responses and the Distributional Target}
In the retailer example, the prompt~$\prompt$ describes a product, $\rawoutput$
denotes a complete human response consisting of a (rating,review) pair, 
and $\synoutput$ denotes the corresponding model-generated response. We
compare $\rawoutput$ and $\synoutput$ 
using
a fixed postprocessing map $\postprocessing$. In this context, $\postprocessing$
may encode the review content as a text embedding, extract the reported
rating, or measure sentiment or emotion. Applying the same map to human
and generated responses yields the quantities used for comparison: 
\[
    \answer=\postprocessing(\rawoutput),
    \qquad
    \synanswer=\postprocessing(\synoutput).
\]
Let $\distrho$ denote the distribution of prompts on $\spaceofprompts$. In
the retailer example, $\distrho$ describes which products are studied; in
training, it is approximated by the empirical distribution over the
training prompts. We denote the conditional distributions of the full
human and model-generated responses by 
\[
    \distP_{\mathrm{raw}}(\prompt) = \Law(\rawoutput\mid\prompt),  \qquad \distpi_{\parameter}(\prompt)  = \Law(\synoutput\mid\prompt),
\]
respectively. This induces the corresponding 
distributions over the output of the post-processing map: 
\[ 
        \distP^h(\prompt) =
        \postprocessing_{\#}\distP_{\mathrm{raw}}(\prompt) =
        \Law(\answer\mid\prompt), \qquad
        \pi_{\theta}^h = \postprocessing_{\#}\distpi_{\parameter}(\prompt) =
        \Law(\synanswer\mid\prompt). 
\]
Our primary interest is aligning the distribution of the embeddings of  LLM-generated
open-ended reviews  with those of human reviews. 
Ratings and
other characteristics, such as length, sentiment, and emotion, provide
complementary alignment targets. The choice of $\postprocessing$
determines which aspect of the response distribution is compared, while
the model continues to generate complete responses. For any 
chosen characteristic
$\postprocessing_c$ our goal 
is to compute 
parameters
$\parameter$ such that $ 
\pi_{\theta}^{h_c}
\approx \distP^{h_c}(\prompt)$. 
ESPOT doesn't require a complete human response $\rawoutput$: 
we use a response for aligning the LLM to the characteristic $h_c$ provided
$h_c(\rawoutput)$ is well defined.  
For instance, in the retailer example, a human response that only provides
a rating 
can still be used to improve the model's
prediction of rating frequencies. 
We develop the alignment
objective and its training signal for any fixed $\postprocessing$. This
construction applies to any characteristic, e.g. rating, embedding of the entire review, sentiment
of the review, etc.

\subsection{Standard Alignment Approaches}
We introduce standard alignment approaches and provide explanations on why
our distributional objective is necessary and distinct. First, we consider
the case where full human responses $\rawoutput$ are available, and can
serve as direct targets for supervised fine-tuning. 

\paragraph{Supervised fine-tuning (SFT).}
Given a
prompt $\prompt$, SFT maximizes the conditional  log-likelihood of the
full human response \(y\):  
\[
    \objective_{\mathrm{SFT}}(\parameter) = \EE_{\prompt \sim \distrho}
    \EE_{\rawoutput \sim \distP_{\mathrm{raw}}(\prompt)} \left[ \log
      \distpi_{\parameter}(\rawoutput \mid \prompt) \right]. 
\]
For an autoregressive language model, SFT maximizes the likelihood of the
entire human response, including details not retained by
$\postprocessing$. At the population level, this is equivalent to
minimizing the expected KL divergence between the human response distribution to the model distribution. Thus, when the human distribution is
representable by the model, it is 
optimal for 
the SFT
objective, and 
the post-processed LLM responses are completely aligned with the human
responses. 
However, with 
finite data 
optimizing the full-response likelihood 
isn't guaranteed to 
yield
the best agreement on the particular response characteristics of
interest. Moreover, complete responses 
can be scarce even when partial
observations, e.g. ratings without reviews, remain
plentiful. These considerations motivate an objective that directly targets the distributions of
selected characteristics and uses the human observations available for each.

\paragraph{Reinforcement learning from human feedback (RLHF).}
In the preference-based alignment approach, human
evaluators compare candidate outputs, and this information is used to train a reward model
$\reward_{\mathrm{HF}}(\prompt,\synoutput)$~\citep{CLBMLA2017, ZSWBRACI2019}. 
The 
goal in RLHF approach to alignment is 
\[
  \max~\objective_{\mathrm{RLHF}}(\parameter) = \EE_{\prompt\sim\distrho}
  \EE_{\synoutput\sim\distpi_{\parameter}(\prompt)} \left[
    \reward_{\mathrm{HF}}(\prompt,\synoutput) - \beta \log \frac{
      \distpi_{\parameter}(\synoutput\mid\prompt) }{
      \distpi_{\mathrm{ref}}(\synoutput\mid\prompt) } \right],
\]
i.e. maximize the reward $\reward_{\rm HF}$ subject to Kullback-Leibler
regularization with respect to the reference measure 
$\distpi_{\mathrm{ref}}$ 
with $\beta>0$ controlling the regularization strength.  Unlike SFT, which increases the likelihood of observed human responses, this procedure
encourages outputs that receive higher scores under the learned model of
human preferences. 


Note that maximizing
the reward model $\reward_{\mathrm{HF}}(\prompt,\synoutput)$
is likely to produce outcomes~$\synoutput$ that are preferred by humans; not those that are actually seen in human responses. Consequently, the distribution of responses from a LLM fine-tuned using the RLHF approach is unlikely to be close to the distribution of human responses. 
To translate the goal of learning to reproduce the distribution of
responses of the target human population into a training
objective, we seek a statistical criterion whose expected value is
optimized by matching the target distribution. This motivates our use of
proper scoring rules and, specifically, the energy score. 

\subsection{Distributional alignment via energy score maximization}
In energy-score-based approaches to distribution learning~\citep{BDD17,CJS24,SMe25}, the training objective accounts for both
proximity to human observations and variation among generated
responses. To construct this objective, we start by defining a distance
between individual responses $\rawoutput$ and $\synoutput$. 

\paragraph{Distance between responses}
Let $\HH$ be a Euclidean or separable Hilbert space, and let
 $\postprocessing:\spaceofrawoutputs\to\HH$ be the postprocessing map. For two full responses $\rawoutput,\rawoutput'\in\spaceofrawoutputs$, define the
induced distance 
\begin{equation}
  \distance_{\postprocessing}(\rawoutput,\rawoutput') = \left\| \postprocessing(\rawoutput) - \postprocessing(\rawoutput') \right\|_{\HH}.
  \label{eqn-distance}
\end{equation}
Note that in our setup, $\postprocessing$ can be applied to both the human
and LLM responses. 

\begin{example}[Categorical responses]
\label{ex:categorical-distance}
Suppose each response $\rawoutput$ reports one of $L$ categories, e.g.
an option in a survey or a rating. Take $\HH=\RR^L$ and define 
\[
    \postprocessing(\rawoutput) = \frac{1}{\sqrt{2}} \operatorname{onehot}\bigl(\rawoutput\bigr),
\]
where the one-hot encoding has one at the reported category and zeros elsewhere. For example, the categories low, neutral, and high are encoded as $(1,0,0)$, $(0,1,0)$, and $(0,0,1)$, respectively. The factor $1/\sqrt{2}$ makes the induced Euclidean
distance equal to the binary mismatch distance:
\[
    \distance_{\postprocessing}(\rawoutput,\rawoutput') = \frac{1}{\sqrt{2}} \left\| \operatorname{onehot}\bigl( \rawoutput \bigr) - \operatorname{onehot}\bigl(\rawoutput' \bigr) \right\|_2 = \mathbf{1}\{ \rawoutput \neq \rawoutput' \}.
\]
Thus, any rating mismatch response leads to distance one.
\end{example}

\begin{example}[Text embeddings]
\label{ex:embedding-distance}
To compare open-ended review texts, take $\HH=\RR^d$ and let
$\postprocessing(\rawoutput)$ be a fixed, normalized embedding of the
review text contained in the response~$\rawoutput$. For example,
$\postprocessing$ may extract the review text, encode it using
Qwen3-Embedding-0.6B~\citep{zhang2025qwen3}, and normalize the resulting
vector to unit Euclidean norm. The encoder is held fixed, and the same
procedure is applied to human and generated reviews. The induced distance
is 
\[ 
  \distance_{\postprocessing}(\rawoutput,\rawoutput') = \left\|
    \postprocessing(\rawoutput) - \postprocessing(\rawoutput') \right\|_2
  = \sqrt{ 2-2\left\langle \postprocessing(\rawoutput),
      \postprocessing(\rawoutput') \right\rangle }. 
\]
Unlike the categorical distance in Example~\ref{ex:categorical-distance},
this distance can distinguish more nuanced components within the reviews
whenever their text embeddings differ. As a toy illustration with $d=2$,
suppose a human review $\rawoutput$ and two generated reviews 
$\synoutput,\synoutput'$ have unit embeddings
\[
    \postprocessing(\rawoutput)=(1,0)^\top, \quad \postprocessing(\synoutput)=(0.8,0.6)^\top, \quad \postprocessing(\synoutput')=(0.8,-0.6)^\top.
\]
Consequently, the generated-to-human distance is $
\distance_{\postprocessing}(\synoutput,\rawoutput) = \sqrt{0.4},$ whereas
the generated-to-generated distance is $
\distance_{\postprocessing}(\synoutput,\synoutput') = 1.2.$ Importantly,
what these distances capture depends on the chosen embedding
model. Improved distributional alignment in embedding space need not imply
improved alignment of all possible textual attributes. 
\end{example}

\paragraph{Energy distance}
The response distance in \eqref{eqn-distance} induces a discrepancy
between probability distributions called the \emph{energy distance}, named
by analogy with gravitational potential energy. For two distributions
$\mu$ and $\nu$ over $\spaceofrawoutputs$, define the energy distance $D_{\postprocessing}(\mu,\nu)$~\citep{SRi13} with respect to $\distance_{\postprocessing}$ as 
\begin{equation}
    D_{\postprocessing}(\mu,\nu) =  2\EE\distance_{\postprocessing}(U,V) -
    \EE\distance_{\postprocessing}(U,U') -
    \EE\distance_{\postprocessing}(V,V'), 
    \label{eqn-energy-distance}
\end{equation}
where $U,U',V,V'$ are all independent, 
$U,U'\sim\mu$, and
$V,V'\sim\nu$. When \(\mu\) is the model distribution and \(\nu\) is the
human distribution, the three terms have complementary roles. The first
cross-distribution term favors proximity to human responses, while
subtracting the model--model term counteracts concentration on a few
typical responses. Changing the model distribution affects both terms, so
proximity and spread are balanced jointly rather than optimized
independently. The last human--human term is constant given a fixed human
reference dataset and sets the baseline. Thus, the criterion targets
distributional agreement rather than proximity or diversity alone and
depends only on $\postprocessing_{\#}\mu$ and
$\postprocessing_{\#}\nu$. In particular, $D_{\postprocessing}(\mu,\nu)=0$
whenever $\mu=\nu$. If $\postprocessing$ is one-to-one, then
$D_{\postprocessing}(\mu,\nu)>0$ whenever $\mu\ne\nu$~\citep{Lyo13}.

\begin{example}[Energy distance for categorical responses]
\label{ex:categorical-energy}
Continuing Example~\ref{ex:categorical-distance}, fix a prompt $\prompt$
and let $\mu=\distpi_{\parameter}(\prompt)$ and
$\nu=\distP_{\mathrm{raw}}(\prompt)$ denote the model and human
distributions over full responses. Write $q_\ell$ and $p_\ell$ for their
respective probabilities of reporting category $\ell$. For independent
$U\sim\mu$ and $V\sim\nu$, the distance is one exactly when their encoded
categories differ, so 
\[
    \EE\distance_{\postprocessing}(U,V) =
    \PP\bigl(\postprocessing(U)\neq\postprocessing(V)\bigr) =
    1-\sum_{\ell=1}^{L}q_\ell p_\ell. 
\]
With analogous expressions for the two within-distribution terms,
substituting into \eqref{eqn-energy-distance} gives 
\[
    D_{\postprocessing}(\mu,\nu) = 2\left(1-\sum_{\ell=1}^{L}q_\ell p_\ell\right) -\left(1-\sum_{\ell=1}^{L}q_\ell^2\right) -\left(1-\sum_{\ell=1}^{L}p_\ell^2\right)  = \sum_{\ell=1}^{L}(q_\ell-p_\ell)^2.
\]
Thus, the energy distance is zero exactly when every category occurs with
the same probability in the human and generated populations. For example,
suppose the human probabilities of low, neutral, and high ratings are
$(0.2,0.2,0.6)$. A model that generates only high-rated reviews has
probabilities $(0,0,1)$ and energy distance 
\[
    D_{\postprocessing}(\mu,\nu) = (0-0.2)^2+(0-0.2)^2+(1-0.6)^2 = 0.24.
\]
Minimizing only the generated-to-human distance would instead favor
concentrating all probability on the most common category. Since
$q_1+q_2+q_3=1$, 
\[
    \EE\distance_{\postprocessing}(U,V) = 1-(0.2q_1+0.2q_2+0.6q_3) = 0.8-0.4q_3.
\]
This expression is minimized at $q_3=1$, giving an expected distance of
$0.4$. In contrast, a model matching the human probabilities
$(0.2,0.2,0.6)$ has the larger expected distance 
\[
    \EE\distance_{\postprocessing}(U,V) = 1-(0.2^2+0.2^2+0.6^2) = 0.56.
\]
Thus, eliminating the low and neutral responses improves the
generated-to-human term alone, even though these categories represent
$40\%$ of the human population. The full energy criterion reverses this
preference, assigning energy distance zero to the distribution-matching
model and $0.24$ to the concentrated model. It therefore targets the
population's category frequencies rather than merely its most likely
response. 
\end{example}

\paragraph{Energy-score training objective}
We are now ready to apply the energy distance to the model and human
response distributions conditional on the same prompt. Given $\prompt$,
let $\synoutput,\synoutput'\sim\distpi_{\parameter}(\prompt)$ and
$\rawoutput,\rawoutput'\sim\distP_{\mathrm{raw}}(\prompt)$ be mutually
independent. Since the human--human term in \eqref{eqn-energy-distance}
does not depend on $\parameter$, we consider the objective 
\begin{equation}
    \objective(\parameter) = \EE_{\prompt\sim\distrho} \EE_{\substack{
        \synoutput,\synoutput'\sim\distpi_{\parameter}(\prompt)\\
        \rawoutput\sim\distP_{\mathrm{raw}}(\prompt) }} \left[
      -\distance_{\postprocessing}(\synoutput,\rawoutput) +
      \frac12\distance_{\postprocessing}(\synoutput,\synoutput') \right]. 
    \label{eqn-objective}
\end{equation}
This is the expected energy score under the maximization convention
\citep{GRa07}. Indeed, after rearrangement, \eqref{eqn-energy-distance}
gives 
\begin{equation*}  
        \EE_{\prompt\sim\distrho} \left[ D_{\postprocessing} \left(
            \distpi_{\parameter}(\prompt), \distP_{\mathrm{raw}}(\prompt)
          \right) \right]  = -2\objective(\parameter) -
        \EE_{\prompt\sim\distrho}
        \EE_{\rawoutput,\rawoutput'\sim\distP_{\mathrm{raw}}(\prompt)}
        \left[ \distance_{\postprocessing}(\rawoutput,\rawoutput')
        \right].  
    \label{eqn-objective-energy-equivalence}
\end{equation*}
The last term depends only on the human population and is constant in
$\parameter$. Thus, maximizing $\objective$ is equivalent to minimizing
the expected energy distance between the prompt-conditional human and
model response distributions, as measured through $\postprocessing$. 

The preceding construction targets one selected characteristic. To align
several characteristics, such as rating frequencies and review content, we
combine their energy-score objectives. Let
$\postprocessing_c:\spaceofrawoutputs\to\HH_c$, $c=1,\ldots,C$, denote the
selected postprocessing maps, and let $\objective_c$ be the objective in
\eqref{eqn-objective} evaluated using $\postprocessing_c$. We combine
their scores as 
\begin{equation}
    \objective_{\mathrm{multi}}(\parameter) = \sum_{c=1}^{C}
    \lambda_c\objective_c(\parameter), \qquad \lambda_c\geq 0, \quad
    \sum_{c=1}^{C}\lambda_c>0. 
    \label{eqn-multi-objective}
\end{equation}
The weights $\lambda_c$ specify the relative emphasis on $\objective_c$, and take the scale of the corresponding distance function into account. Each component depends on the human response only through its processed answer
$\postprocessing_c(\rawoutput)$. In training, the expectation with respect to the human distribution is approximated using only the records for which this quantity is observed, while the expectation with respect to the model distribution is estimated from newly generated complete
responses. In our product-review example, the rating component uses all
observed ratings, including those without an accompanying review, whereas
the 
review component
uses only records with reviews. The human reference
averages are formed separately for each component, allowing partial
records to contribute without requiring missing review texts to be
imputed. 

\begin{remark}[Connection to kernel mean discrepancy]
The energy-score objective in \eqref{eqn-objective} also has a kernel interpretation. Fix a reference response $\rawoutput_0\in\spaceofrawoutputs$. Applying the construction of \citet[Proposition~3 and Lemma~12]{SSGF13} to the Hilbert space distance between postprocessed responses in \eqref{eqn-distance} gives the positive semidefinite kernel
\[
    k_{\postprocessing}(\rawoutput,\rawoutput') = \frac12\left[ \distance_{\postprocessing}(\rawoutput,\rawoutput_0) + \distance_{\postprocessing}(\rawoutput',\rawoutput_0) - \distance_{\postprocessing}(\rawoutput,\rawoutput') \right].
\]
Write $k=k_{\postprocessing}$ and let $\mathcal H_k$ denote its reproducing kernel Hilbert space. The MMD between $\mu$ and $\nu$ is the largest difference in expectations over test functions in the unit ball of $\mathcal H_k$:
\[
    \operatorname{MMD}_k(\mu,\nu) = \sup_{\|f\|_{\mathcal H_k}\leq 1} \left|\EE_{U\sim\mu}f(U)-\EE_{V\sim\nu}f(V)\right|.
\]
Equivalently, MMD is the distance between the kernel mean embeddings of $\mu$ and $\nu$. Under the stated moment conditions, for mutually independent $U,U'\sim\mu$ and $V,V'\sim\nu$, its square satisfies
\[
    \operatorname{MMD}_k^2(\mu,\nu) = \EE k(U,U')+\EE k(V,V')-2\EE k(U,V) = \frac12 D_{\postprocessing}(\mu,\nu).
\]
The last equality follows by substituting the kernel above and canceling all terms involving $\rawoutput_0$ \citep[Theorem~22]{SSGF13}. Thus, maximizing the energy-score objective is equivalent to minimizing the squared MMD averaged over prompts. In independent work, \citet{diamant2026kcgm} use the same energy-distance construction for continuous features and optimize a KL-regularized squared MMD objective using score-function gradients. ESPOT uses the feature-matching term without the KL penalty to align generated and human response distributions for each prompt.
\end{remark}


\section{ESPOT: Energy Score POst-Training} \label{sec:ESPOT_algorithm}
We now use the energy distance to construct a training objective for the model and human response distributions conditional on the same prompt. For a fixed postprocessing map \(h\), we first derive a policy-gradient representation, then estimate its feedback from human observations and generated response groups, and finally implement the updates through GRPO \citep{SWZ24}.

\begin{lemma}[Policy gradient]
\label{lem-policy-gradient}
Assume that for every $\prompt\in\spaceofprompts$ and
$\synoutput\in\spaceofrawoutputs$, the conditional probability
$\distpi_{\parameter}(\synoutput\mid\prompt)$ is strictly positive and
differentiable in $\parameter$. All expectations are finite, and
differentiation may be interchanged with the expectations defining
$\objective$. Under these assumptions, define the population advantage 
\begin{equation} 
        \advantage(\parameter,\prompt,\synoutput) ={} \EE_{\synoutput'\sim\distpi_{\parameter}(\prompt)} \left[ \distance_{\postprocessing}(\synoutput,\synoutput') \right] - \EE_{\rawoutput\sim\distP_{\mathrm{raw}}(\prompt)} \left[ \distance_{\postprocessing}(\synoutput,\rawoutput) \right].
    \label{eq:policy_gradient_adv}
\end{equation}
Then the energy-score objective in \eqref{eqn-objective} satisfies
\begin{equation}
    \nabla_{\parameter}\objective(\parameter) = \EE_{\prompt\sim\distrho} \EE_{\synoutput\sim\distpi_{\parameter}(\prompt)} \left[ \advantage(\parameter,\prompt,\synoutput) \nabla_{\parameter} \log\distpi_{\parameter}(\synoutput\mid\prompt) \right].
    \label{eqn-policy-gradient}
\end{equation}
\end{lemma}

The proof is deferred to \Cref{sec-lem-policy-gradient-proof} and follows
a standard policy-gradient argument using the log-derivative identity. The
resulting gradient has the advantage-weighted form underlying PPO-based
RLHF \citep{SWD17,ZSWBRACI2019}, with the advantage determined by the
distributional objective. For the combined objective in
\eqref{eqn-multi-objective}, linearity gives the same policy-gradient
representation with the population advantage 
\begin{equation}
    \advantage_{\mathrm{multi}} (\parameter,\prompt,\synoutput) = \sum_{c=1}^{C}\lambda_c \advantage_c(\parameter,\prompt,\synoutput),
    \label{eqn-multi-population-advantage}
\end{equation}
where $\advantage_c$ is defined by \eqref{eq:policy_gradient_adv} using
$\postprocessing_c$, and the component weights are fixed. We next estimate
these component-specific signals from human observations and generated
response groups. 

\paragraph{Empirical advantage estimation}
For a prompt $\prompt$, sample $G\geq 2$ responses
$\synoutput_1,\ldots,\synoutput_G$ independently from the current policy
$\distpi_{\parameter}(\prompt)$. Independently, draw $K_{\mathrm{hum}}$
human references $\rawoutput_1,\ldots,\rawoutput_{K_{\mathrm{hum}}}$
uniformly with replacement from the observed responses to the same
prompt. For each generated response $\synoutput_i$, $i=1, \ldots, G$,  we replace the
expectations in \eqref{eq:policy_gradient_adv} with sample averages to define
\begin{equation}
    A_i = \frac{1}{G-1}\sum_{\ell\neq i}
    \distance_{\postprocessing}(\synoutput_i,\synoutput_\ell) -
    \frac{1}{K_{\mathrm{hum}}}\sum_{r=1}^{K_{\mathrm{hum}}}
    \distance_{\postprocessing}(\synoutput_i,\rawoutput_r), 
    \label{eqn-empirical-energy-advantage}
\end{equation}
where $\synoutput_i$ is compared with all other model outputs $\{\synoutput_\ell\}_{\ell \neq i}$, and with
the human 
responses.  The advantage-weight $A_i$ 
favors a model response $\synoutput_i$ that is 
close to the human data but 
at the same time diverse from other model responses $\synoutput_{\ell}$,
$\ell \neq i$.
Averaging the leave-one-out $(\synoutput_i,\synoutput_{\ell})$-terms over
the response group yields the second-order $U$-statistic that estimates the
expected distance between two independent model responses for a fixed
prompt and policy.  

For multiple alignment components, let $A_{i,c}$ denote the estimator in
\eqref{eqn-empirical-energy-advantage} computed using $\postprocessing_c$
and its corresponding human reference set. The same generated response
group can support all components, while each human reference set contains
records for which the required processed answer is observed. The raw
combined estimate corresponding to \eqref{eqn-multi-population-advantage}
is $A_{i,\mathrm{multi}}=\sum_{c=1}^{C}\lambda_c A_{i,c}$. We refer to
policy-gradient training with the empirical energy advantage in
\eqref{eqn-empirical-energy-advantage}, or its multi-component
combination, as \emph{Energy Score POst-Training}, abbreviated
ESPOT. These advantages can be used with any policy-gradient optimizer,
with its main focus on the distributional alignment of the repeated
generations.

\paragraph{Policy optimization}
We implement the policy update using GRPO~\citep{SWZ24}, starting from an
SFT checkpoint in our experiments. Specifically, we center and normalize
$\{A_i\}_{i=1}^{G}$ within each response group and use the resulting
values as fixed response-level advantages in GRPO's clipped token-level
surrogate. We alternate policy updates with fresh generations, recomputing
the advantages as the model distribution changes. The feedback is computed
directly through \eqref{eqn-empirical-energy-advantage} and no separate
reward model or value-function critic was trained. For multiple alignment
components, we first center and scale each component over the responses
within a prompt group for which that component is defined, then combine
the standardized components using fixed weights to obtain a response-level
reward.  Algorithm~\ref{alg:energy-grpo} summarizes the procedure for a single postprocessing map $\postprocessing$.\footnote{Following the original GRPO experiments~\citep{SWZ24}, we use an SFT checkpoint as the initial policy.}


\begin{algorithm}[ht!]
\caption{ESPOT implemented through GRPO}
\label{alg:energy-grpo}
\begin{algorithmic}[1]
\REQUIRE Human dataset $\dataset=\{(\prompt_j,y_{j,r}): j\in[N],\ r\in[n_j]\}$, where $\{ y_{j,r} \}_{r=1}^{n_j}$ are the observed responses to $\prompt_j$; initial policy parameter $\parameter_0$; fixed postprocessing map $\postprocessing$; group size $G\geq 2$;  batch size $B$;  policy updates per batch $\mu$; human-reference size $K_{\mathrm{hum}}$; epochs number $N_{\mathrm{ep}}$; clipping parameter $\epsilon>0$.
\STATE Initialize $\parameter\leftarrow\parameter_0$.
\FOR{epoch $=1,\ldots,N_{\mathrm{ep}}$}
\FOR{each batch $\mathcal{B}\subset[N]$ of $B$ prompts}
    \STATE Set  $\parameter_{\mathrm{old}}\leftarrow\parameter$.
    \FOR{each $j\in\mathcal{B}$}
        \STATE Generate $\synoutput_{j,1},\ldots,\synoutput_{j,G}\overset{\mathrm{iid}}{\sim}\distpi_{\parameter_{\mathrm{old}}}(\cdot\mid\prompt_j)$.
    \STATE Independently sample $y_1,\ldots,y_{K_{\mathrm{hum}}}$ uniformly with replacement from $\{y_{j,1},\ldots,y_{j,n_j}\}$.
    \STATE Compute the energy advantages $\{A_{j,i}\}_{i=1}^{G}$ using \eqref{eqn-empirical-energy-advantage}.
    \STATE Center and normalize the advantages within the group to obtain $\{\widehat A_{j,i}\}_{i=1}^{G}$.
    \ENDFOR
    \STATE Update $\parameter$ by $\mu$ gradient descent steps on the clipped token-level GRPO loss
    \[
    \mathcal{L}(\parameter)= - \frac{1}{BG}\sum_{j\in\mathcal{B}}\sum_{i=1}^{G}\frac{1}{T_{j,i}}\sum_{t=1}^{T_{j,i}}\min\Big\{w_{j,i,t}(\parameter)\widehat A_{j,i},\ \operatorname{clip}\big(w_{j,i,t}(\parameter),1-\epsilon,1+\epsilon\big)\widehat A_{j,i}\Big\},
    \]
    where $T_{j,i}$ is the number of tokens in $\synoutput_{j,i}$ and $w_{j,i,t}(\parameter)= \frac{\distpi_{\parameter}(\synoutput_{j,i,t}\mid\prompt_j,\synoutput_{j,i,<t})}{\distpi_{\parameter_{\mathrm{old}}}(\synoutput_{j,i,t}\mid\prompt_j,\synoutput_{j,i,<t})}$.
\ENDFOR
\ENDFOR
\RETURN Fine-tuned policy $\distpi_{\parameter}$.
\end{algorithmic}
\end{algorithm}


\section{Experiments on Goodreads Book Reviews}\label{sec:goodread_experiment}
We demonstrate the efficacy of ESPOT on the Goodreads Book Graph dataset
\citep{WMNM19}, which provides book metadata, reader ratings, and
open-ended reviews collected from the book review website Goodreads in
late 2017. 

\subsection{Experimental Setup}

\paragraph{Data Preparation}
We draw a cross-genre sample of 3,000 training books and 200 held-out test
books covering all eight genres, using proportional stratified sampling
across the genres. 
For 
each
book we keep a fixed panel of 64 complete (rating, review) pairs, 
with reviews being restricted to
English-language
reviews.
In order to avoid sparse categories, we  grouped the 
1-to-5-star rating 
into low (1--2 stars), neutral (3
stars), and high (4--5 stars). 
The prompt $\prompt$ only consisted of 
book's metadata, 
e.g. 
title, authors, publication
year, and description. 
The model output is a JSON object containing a rating group followed by the review text. Figure~\ref{fig:goodreads-example} shows an
example of the prompt and a human (rating,review) response. 

Our goal in this set of experiments is to understand the sample efficiency
of ESPOT. Recall that 
ESPOT 
aligns the distributions of the rating 
and the conditional distribution of the review embedding, given the rating, as separate objectives, and the two need not be learned from the
same records; specifically, a rating without 
the corresponding review
still informs the rating
objective. Given this structure, we also want to understand whether
plentiful rating observations can help create a better estimate for the
distribution of the review embedding. We achieve these goals by running
the following two sets of experiments.
\begin{enumerate}[(i)]
\item \emph{Complete data experiments}: training uses $n \in
  \{4, 8, 16, 32, 64\}$ 
  selected (rating, review) pairs. 
\item \emph{Incomplete data experiments}: 
  training uses all $64$ ratings for each book but only $n \in
  \{4, 8, 16, 32, 64\}$ reviews. 
\end{enumerate}
Training for each review budget $n$ is conducted with 10 random seeds, which differ in the selected reviews, low-rank adaptation (LoRA) initialization, data order, and rollout sampling. Appendix~\ref{app:goodreads} gives full details of the dataset, training and evaluation, together with additional results. 

\begin{figure}[t]
\centering
\begin{tcolorbox}[enhanced, colback=gray!3, colframe=gray!55, boxrule=0.5pt, arc=2pt, left=4pt, right=4pt, top=5pt, bottom=5pt, fonttitle=\bfseries\small,
  title={Prompt $\prompt$: book metadata}]
\begin{lstlisting}[style=gdbox, belowskip=8pt]
Title: Alan Turing: The Enigma
Author(s): Andrew Hodges; Douglas R. Hofstadter (Foreword)
Publication year: 2000
Publisher: Walker Books
Description: Alan Turing (1912-54) was a British mathematician who made history. His breaking of the German U-boat Enigma cipher in World War II [...]
\end{lstlisting}
\tcbsubtitle[fontupper=\bfseries\small]{Human response $\rawoutput$: 4 stars $\to$ high}
\begin{lstlisting}[style=gdbox, aboveskip=4pt]
{"review_rating_group": "high",
 "review_text": "Fascinating and dense read that covers not just Turing's life, but the history of math, history of theory behind computers, political/military history, and most importantly life as a relatively open homosexual man in the 20th century. It's just a really dense read. I had to tap out 2/3 of the way through. I enjoyed it, but couldn't keep up with the granular level of the math."}
\end{lstlisting}
\end{tcolorbox}
\caption{An example prompt--response pair for a held-out test book. The prompt contains only book metadata; the system message and output-format instructions are omitted here (see Figure~\ref{fig:goodreads-prompt-preview}). The response is one of the book's 64 human reviews, written in the JSON format used for SFT targets.}
\label{fig:goodreads-example}
\end{figure}

\paragraph{Model training}
We initialize from Qwen2.5-3B-Instruct and train LoRA adapters. Each run
consists of one epoch of SFT followed by two epochs of ESPOT, implemented
through GRPO. SFT trains on the same records as ESPOT. 
Note that in the \emph{incomplete data} 
experiment 
a rating-only record supervises only the rating group: its target ends
right where the review text would begin and carries no end-of-sequence
token, so the model is never taught to prematurely stop before writing a review.
We generate $G=16$ complete (rating, review) pairs per prompt and
construct two feedback components based on pairwise energy comparisons:
one for the marginal rating distribution and one for the
rating-conditional distribution of review embeddings. The rating component
targets the book's rating distribution, using a binary mismatch score
between rating groups. This distribution is estimated from the book's
observed ratings: the $n$ selected ratings in the \emph{complete data} setting and all 64 ratings in the \emph{incomplete data} setting.
We use 
un-squared Euclidean distances between
normalized embeddings from a frozen Qwen3-Embedding-0.6B encoder to
measure the discrepancy between reviews: each model-generated review was
compared with the other model-generated reviews, and with the 
human reviews for the same book and rating 
category.
We center and normalize 
the 
rating and review components separately within each response group, and combine them
with weights $\lambda_{\mathrm{rating}}=0.2$ and
$\lambda_{\mathrm{text}}=0.8$. Each run uses a single 48\,GB-class GPU
(NVIDIA RTX A6000 or L40S) and takes about 9--20 GPU-hours; the full set
of experiments used about 1{,}240 GPU-hours. The full reward,
hyperparameters, and compute are given in
Appendix~\ref{app:goodreads-training}. 

\paragraph{Evaluation protocol}
We compare three models on the $200$ test books: the base model (Base),
SFT (SFT), and the SFT checkpoint after ESPOT (SFT+ESPOT). During
evaluation, every model generates $M=64$ 
complete responses for each book,
which are compared with the book's full panel of 64 human reviews. 
The primary metric of interest is the energy distance between embeddings of the model and human reviews. The additional measures of interest are listed in Table~\ref{tab:goodreads-evaluation-metrics}. We use three different
encoders to generate the embeddings of the reviews:  
Qwen3-Embedding-0.6B (the encoder used for training), 
BGE-M3~\citep{chen-etal-2024-m3} and
E5~\citep{wang2022text}. The two independent encoders test whether
improvements 
are robust with respect to the embedding used. We also represent each review by its five-dimensional sentiment probability vector and its
28-dimensional emotion-score vector from frozen
classifiers.\footnote{Sentiment is measured using
  \texttt{nlptown/bert-base-multilingual-uncased-sentiment}
  \citep{nlptownSentiment}. Emotion is measured using
  \texttt{SamLowe/roberta-base-go\_emotions} \citep{samloweGoEmotions},
  trained on the GoEmotions dataset \citep{demszky2020goemotions}. Both
  classifiers are applied identically to human and generated reviews.} For
all vector representations, we estimate the energy distance $D_h$ defined
in \eqref{eqn-energy-distance}, using unsquared Euclidean distances
between individual representations.

\begin{table}[ht!]
\centering
\small
\caption{Evaluation metrics. Lower values indicate better distributional alignment; for perplexity, lower values mean the model assigns higher likelihood to held-out human reviews.}
\label{tab:goodreads-evaluation-metrics}
\begin{tabular}{p{0.25\linewidth}p{0.7\linewidth}}
\hline
Response characteristic & Evaluation metric \\
\hline
Review-text embeddings & Energy distance using Qwen3-Embedding-0.6B, BGE-M3, and E5 \\
Rating distribution & Jensen--Shannon (JS) and Wasserstein-1 ($W_1$) over rating groups \\
Review length & $W_1$ distance between word-count distributions  \\
Sentiment & $W_1$ distance and energy distance on frozen classifier outputs \\
Emotion & Mean label-wise $W_1$ and energy distance on frozen classifier outputs \\
Human-text likelihood & Perplexity of held-out human reviews \\
\hline
\end{tabular}
\end{table}

\subsection{Experimental Results}
\label{sec:exp_results}
We first assess the improvement of ESPOT over SFT at the full budget of 64
complete reviews per training book, examining alignment across response
characteristics, within rating groups, and across books and genres. We
then examine how the benefit of ESPOT depends on the review budget and the
availability of rating-only observations. Every configuration is trained
with 10 random seeds, and each seed yields an SFT model and an SFT+ESPOT
model obtained by continuing that SFT model with ESPOT. Base denotes
Qwen2.5-3B-Instruct without any fine-tuning. Every discrepancy is computed
separately for each of the 200 test books and then averaged over
books. The population energy distance is nonnegative and equals zero
exactly when the generated and human distributions agree under the
selected representation, while we report unbiased empirical estimates of
this quantity, which are not constrained to be nonnegative and may fall
below zero for individual books. Tables report means and standard
deviations across seeds, and figure intervals are 95\% confidence
intervals across seeds. 

\paragraph{Improvement over SFT}

Table~\ref{tab:goodreads-complete64-main} summarizes the main
comparison. The base model is far from the human reviews, and SFT closes a
large part of this gap on every metric. Starting from SFT, ESPOT reduces
the text energy distance by a further 11.2\% under Qwen3-Embedding, the
encoder 
used in training.
Under the two held-out encoders
the reduction is smaller but still clear: 8.4\% under BGE-M3 and 7.7\%
under E5. Because BGE-M3 and E5 play no role in training, these gains
indicate that ESPOT moves generated reviews closer to human reviews rather
than just exploiting the embedding space 
to improve performance.

\begin{table*}[t!]
\centering
\small
\setlength{\tabcolsep}{6pt}
\begin{tabular}{lcccc}
\toprule
Metric & Base & SFT & SFT+ESPOT & Improvement (\%) \\
\midrule
\multicolumn{5}{l}{\textit{Text distribution}} \\
Qwen energy distance $\downarrow$ & 0.4896 & 0.0368\sdp{0.0004} & \textbf{0.0327}\sdp{0.0005} & $+11.2^\dagger$\sdp{1.4} \\
BGE-M3 energy distance $\downarrow$ & 0.3390 & 0.0288\sdp{0.0004} & \textbf{0.0264}\sdp{0.0005} & $+8.4^\dagger$\sdp{1.6} \\
E5 energy distance $\downarrow$ & 0.2179 & 0.0202\sdp{0.0002} & \textbf{0.0186}\sdp{0.0004} & $+7.7^\dagger$\sdp{1.8} \\
Human-text perplexity $\downarrow$ & 18.65 & \textbf{14.672}\sdp{0.004} & 14.700\sdp{0.006} & $-0.19$\sdp{0.02} \\
\addlinespace[3pt]
\multicolumn{5}{l}{\textit{Rating and length}} \\
Rating JS $\downarrow$ & 0.1251 & \textbf{0.0224}\sdp{0.0008} & 0.0227\sdp{0.0009} & $-1.3$\sdp{2.6} \\
Rating $W_1$ $\downarrow$ & 0.4084 & \textbf{0.1996}\sdp{0.0041} & 0.2024\sdp{0.0056} & $-1.4$\sdp{1.9} \\
Length $W_1$ $\downarrow$ & 60.39 & 33.15\sdp{0.39} & \textbf{31.44}\sdp{0.45} & $+5.1^\dagger$\sdp{1.6} \\
\addlinespace[3pt]
\multicolumn{5}{l}{\textit{Interpretable attributes}} \\
Sentiment-vector energy distance $\downarrow$ & 0.2522 & 0.0249\sdp{0.0016} & \textbf{0.0232}\sdp{0.0016} & $+6.5^\dagger$\sdp{5.3} \\
Emotion-vector energy distance $\downarrow$ & 0.4362 & \textbf{0.0195}\sdp{0.0011} & 0.0196\sdp{0.0010} & $-0.8$\sdp{3.6} \\
\bottomrule
\end{tabular}
\caption{Alignment with human reviews at 64 complete reviews per training book. SFT and SFT+ESPOT entries are means across 10 training replicates, with standard deviations in parentheses. Lower metric values are better; improvements are computed as $100 [\mathrm{SFT}-(\mathrm{SFT+ESPOT})]/\mathrm{SFT}$, so positive values favor SFT+ESPOT. $^\dagger$95\% paired bootstrap intervals exclude zero, both over held-out books and training replicates (10{,}000 resamples; Table~\ref{tab:goodreads-complete64-bootstrap}).}
\label{tab:goodreads-complete64-main}
\end{table*}

Since SFT+ESPOT trains for three epochs and SFT for one, we also conduct an ablation study in which we continue training each SFT model for one and two further SFT epochs on the same data and seeds. Table~\ref{tab:goodreads-epoch-ablation} shows that the additional SFT epochs improve text alignment only modestly, by at most 3.6\%, against 7.7\% to 11.2\% for ESPOT, and at the same number of epochs SFT+ESPOT outperforms three-epoch SFT under all three encoders in every replicate. We report all metrics in  Table~\ref{tab:goodreads-epoch-ablation-full} at Appendix~\ref{app:goodreads-addexp}.

\begin{table}[ht!]
\centering
\small
\setlength{\tabcolsep}{4pt}
\begin{tabular}{lcccccc}
\toprule
Epochs & \multicolumn{2}{c}{Qwen} & \multicolumn{2}{c}{BGE-M3} & \multicolumn{2}{c}{E5} \\
\cmidrule(lr){2-3}\cmidrule(lr){4-5}\cmidrule(lr){6-7}
(SFT+ESPOT) & Distance & Impr.\ (\%) & Distance & Impr.\ (\%) & Distance & Impr.\ (\%) \\
\midrule
1+0 & 0.0368\sdp{0.0004} & -- & 0.0288\sdp{0.0004} & -- & 0.0202\sdp{0.0002} & -- \\
2+0             & 0.0362\sdp{0.0005} & $+1.5$\sdp{1.9} & 0.0282\sdp{0.0003} & $+2.1^\dagger$\sdp{1.6} & 0.0199\sdp{0.0003} & $+1.6$\sdp{2.1} \\
3+0             & 0.0357\sdp{0.0006} & $+2.9^\dagger$\sdp{2.0} & 0.0278\sdp{0.0004} & $+3.6^\dagger$\sdp{1.8} & 0.0195\sdp{0.0003} & $+3.4^\dagger$\sdp{2.0} \\
1+2 (Ours) & \textbf{0.0327}\sdp{0.0005} & $\mathbf{+11.2^\dagger}$\sdp{1.4} & \textbf{0.0264}\sdp{0.0005} & $\mathbf{+8.4^\dagger}$\sdp{1.6} & \textbf{0.0186}\sdp{0.0004} & $\mathbf{+7.7^\dagger}$\sdp{1.8} \\
\bottomrule
\end{tabular}
\caption{Text energy distance at 64 complete reviews per training book, by number of SFT and ESPOT epochs. Improvement is $100[\mathrm{SFT}_{1+0}-\mathrm{model}]/\mathrm{SFT}_{1+0}$, computed within each replicate; positive values favor the model. Means across 10 training replicates, standard deviations in parentheses. $^\dagger$95\% paired bootstrap intervals exclude zero, both over held-out books and training replicates (10{,}000 resamples, Table~\ref{tab:goodreads-epoch-ablation-bootstrap}).}
\label{tab:goodreads-epoch-ablation}
\end{table}

\paragraph{Alignment of other response characteristics}
The other response characteristics are preserved or improved. Returning to
Table~\ref{tab:goodreads-complete64-main}, Length $W_1$ falls by 5.1\% and
sentiment-vector energy distance by 6.5\%. The changes in rating JS,
rating $W_1$ and emotion-vector energy distance are smaller than their
standard deviations across replicates, so the rating and emotion alignment
obtained by SFT is preserved. The only consistent cost is a slight rise in
human-text perplexity, from 14.67 to 14.70. This is expected: SFT directly
maximizes the likelihood of human reviews, whereas ESPOT optimizes the
distribution of sampled reviews and therefore moves slightly away from the
likelihood objective. We also conducted a paired bootstrap over the 200
held-out books, presented in Appendix~\ref{app:goodreads-addexp}
Table~\ref{tab:goodreads-complete64-bootstrap}, which confirms that the
gains in all three text energy distances, length $W_1$ and sentiment are
robust: their 95\% intervals exclude zero whether only the books or also
the training replicates are resampled. None of the rating or emotion
changes is distinguishable from zero once the replicates are resampled.

\begin{figure}[t!]
    \centering
    \begin{subfigure}[b]{0.48\linewidth}
        \centering
        \includegraphics[width=\linewidth]{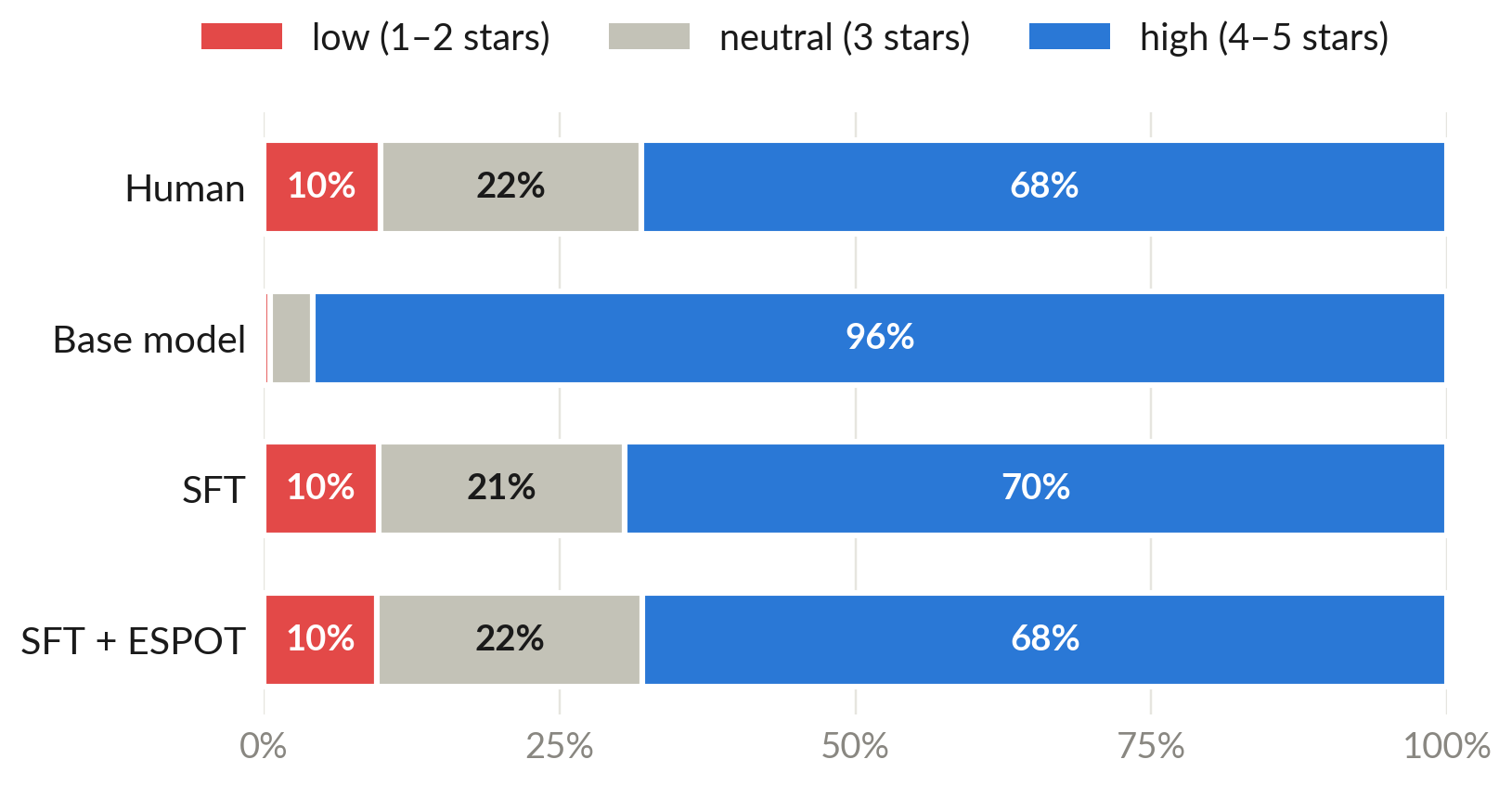}
        \caption{Marginal rating distributions.}
        \label{fig:rating-stacked}
    \end{subfigure}\hfill
    \begin{subfigure}[b]{0.48\linewidth}
        \centering
        \includegraphics[width=\linewidth]{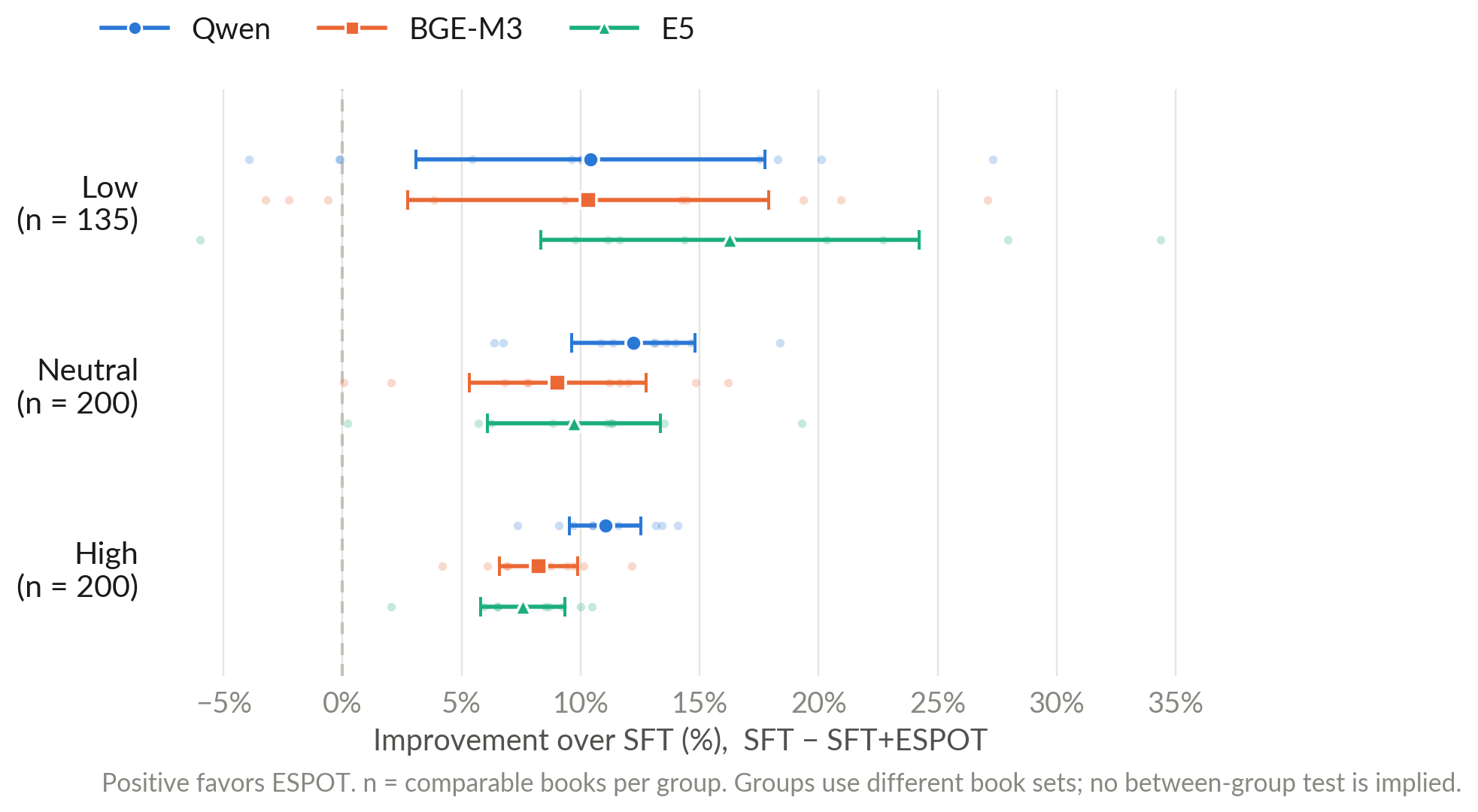}
        \caption{Rating-conditional text alignment.}
        \label{fig:within-group-text}
    \end{subfigure}
    \caption{Rating and text alignment at 64 complete reviews per training
      book: (a) aggregate rating proportions; (b) percentage improvement
      over SFT, SFT minus SFT+ESPOT, with positive values favoring ESPOT.} 
    \label{fig:rating-and-text}
\end{figure}

\paragraph{Rating-conditional 
  alignment of reviews}
The overall (i.e. marginal)
alignment of the review text can be 
achieved by changing the frequencies of the rating categories and/or the content of reviews for each category. In Figure~\ref{fig:rating-and-text} we examine these two aspects
separately. 
In Figure~\ref{fig:rating-stacked}, we compare the frequencies for each of
the review categories. Human reviews are split (10\%, 22\%, 68\%) between
(low, neutral, high), where Base model rates approximately 96\% of books as high. 
The rating distribution of the model after SFT 
is already quite close to the human distribution, 
and ESPOT leaves it largely unchanged -- consistent with the result that rating related metrics reported in Table~\ref{tab:goodreads-complete64-main} are similar between
SFT and ESPOT. The relatively stable rating proportions suggest that the improvement in the
alignment of the review
primarily reflects changes in review content within rating 
category. We examine this in Figure~\ref{fig:within-group-text}: 
ESPOT clearly lowers the energy distance between the embeddings of the model generated reviews and
human reviews across all three 
rating categories at the 95\% confidence level. 

\begin{figure}[t!]
    \centering
    \includegraphics[width=\linewidth]{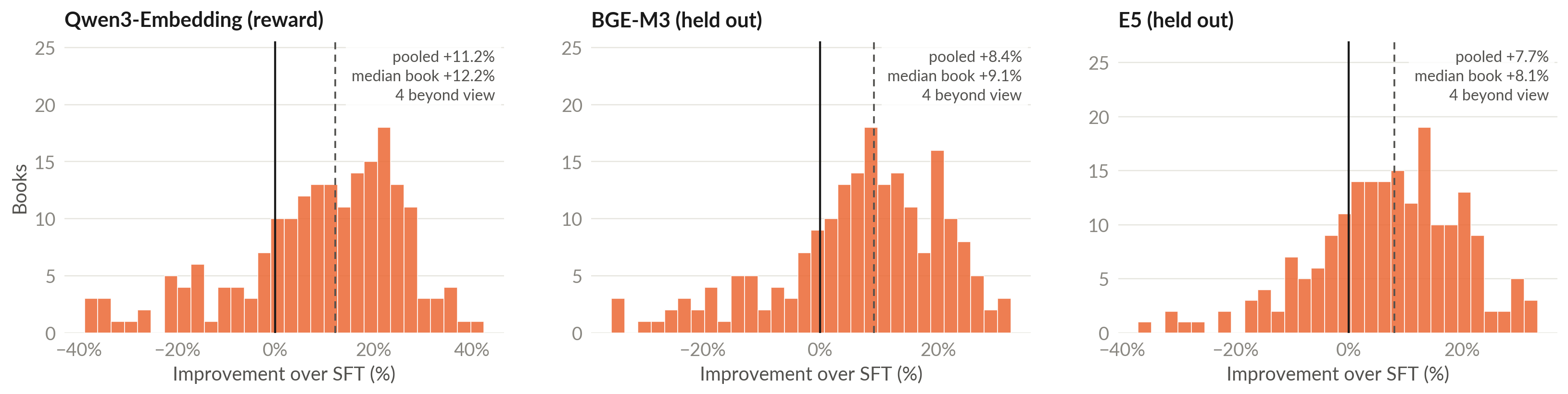}
    \caption{Histogram of per-book percentage difference in the
        energy distance of SFT-generated reviews and SFT+ESPOT-generated
        reviews and human reviews, for the model trained using  $n = 64$ reviews. 
        Positive values favor SFT+ESPOT. The solid (resp. dashed) 
        vertical lines indicate zero (resp. median) per-book improvement. 
        The pooled improvement is the percentage
        reduction in energy distance averaged over books, as reported in
        Table~\ref{tab:goodreads-complete64-main}. Four books in each panel 
        fall outside the displayed range.} 
    \label{fig:hist-comparison}
\end{figure}

\begin{figure}[ht!]
    \centering
    \includegraphics[width=.75\linewidth]{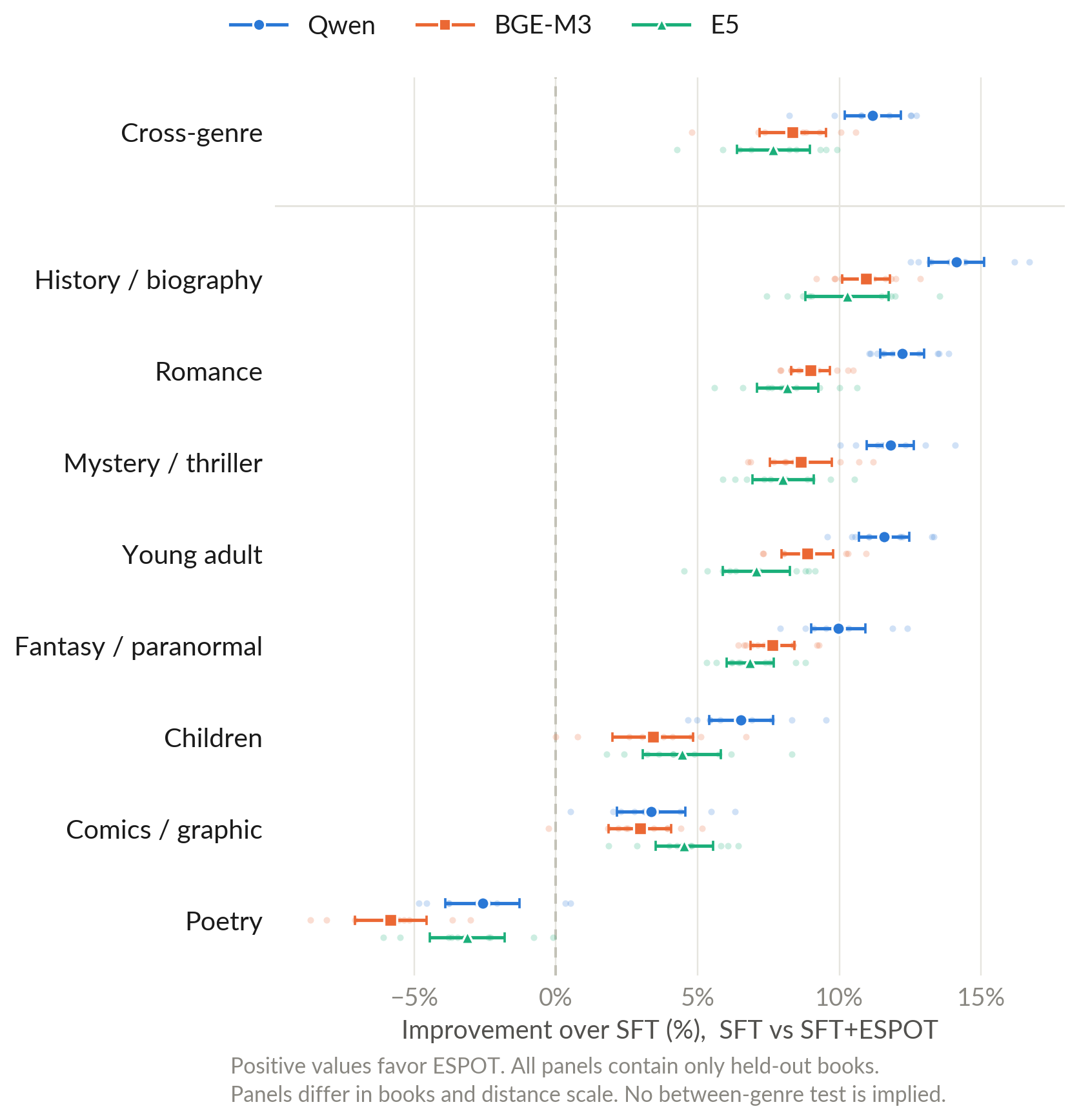}
    \caption{
        Percentage
        improvements in 
        energy distance between SFT and SFT+ESPOT generated reviews and  human 
        reviews when the models are trained using $n=64$ reviews. The first row reports results on the main cross-genre panel of 200 held-out books. Each subsequent row reports results on a separately
        constructed genre-specific panel of 200 held-out books, except for
        poetry, where only 123 eligible held-out books are
        available. Positive values favor SFT+ESPOT.}
    \label{fig:genre_comparison}
\end{figure}

\paragraph{Consistency across books and genres}
We next check whether performance improvement is robust across books and
genres. In Figure~\ref{fig:hist-comparison}, we display a histogram of
  the percentage difference in the energy distance between the embeddings of
  SFT-generated reviews and SFT+ESPOT-generated reviews and human reviews for test books. 
Under each encoder,
74\% to 76\% of books show an improvement, i.e. the energy distance decreases. The median per-book improvements are
12.2\%, 9.1\%, and 8.1\% under Qwen3-Embedding, BGE-M3, and E5,
respectively. These are close to the pooled improvements of 11.2\%, 8.4\%, and 7.7\% reported in
Table~\ref{tab:goodreads-complete64-main}. These results suggest that the
overall gain reflects a broad shift across all books rather than large gains
on a few test books. Figure~\ref{fig:genre_comparison} extends this
comparison to eight 
genre-specific panels of
held-out books.
ESPOT 
improves the alignment for 
all three encoders in seven of the eight genres, by
3\% to 14\% depending on genre and encoder. Poetry is the one exception, with
distances rising by 3\% to 6\%. The three genres with the smallest
effects -- comics, children's books, and poetry -- are also the ones least
represented among the training books, with poetry being under-represented by a wide
margin. 
The smaller gains observed in these underrepresented genres are consistent
with this intuition that any learning algorithm needs sufficient training
examples from a genre to learn how readers respond. 

\begin{figure}[t!]
    \centering
    \includegraphics[width=.9\linewidth]{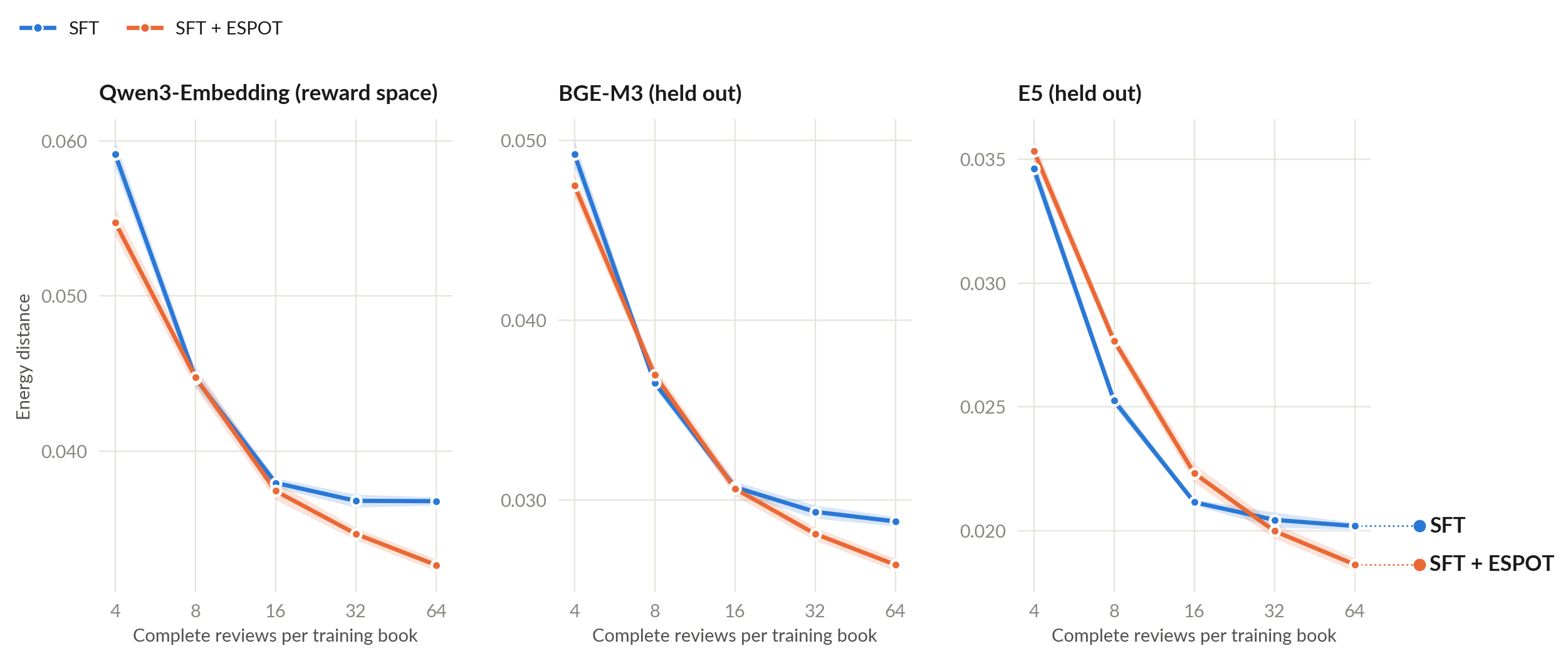}
    \caption{Text energy distance across review budgets in the complete condition, under Qwen3-Embedding, BGE-M3, and E5. The budget is the number of complete reviews per training book. Lower values indicate better alignment.}
    \label{fig:complete-budget}
\end{figure}

\paragraph{How much human review data does ESPOT need?}
We next ask how the benefit of ESPOT is a function of the number of  human reviews available. We vary the number $n$ of reviews per training book over the range $n \in \{4, 8, 16, 32, 64\}$, keeping the training books fixed and giving
both 
SFT and SFT+ESPOT 
the same human reviews for each value of review budget~$n$.
The results plotted in Figure~\ref{fig:complete-budget} show that SFT improves
substantially as $n$ increases from 4 to 16, 
and only modestly for larger $n$. The
additional benefit of ESPOT is mixed 
for small values of $n$, but the benefit is clear for
all three encoders when $n= 32, 64$. ESPOT is,
therefore, most useful in the regime where 
SFT is not able to leverage the additional data. 
Next, we consider the incomplete data setting where the models have access to \emph{all} ratings data, but only $n$ reviews.

\begin{figure}[t!]
    \centering
    \includegraphics[width=.9\linewidth]{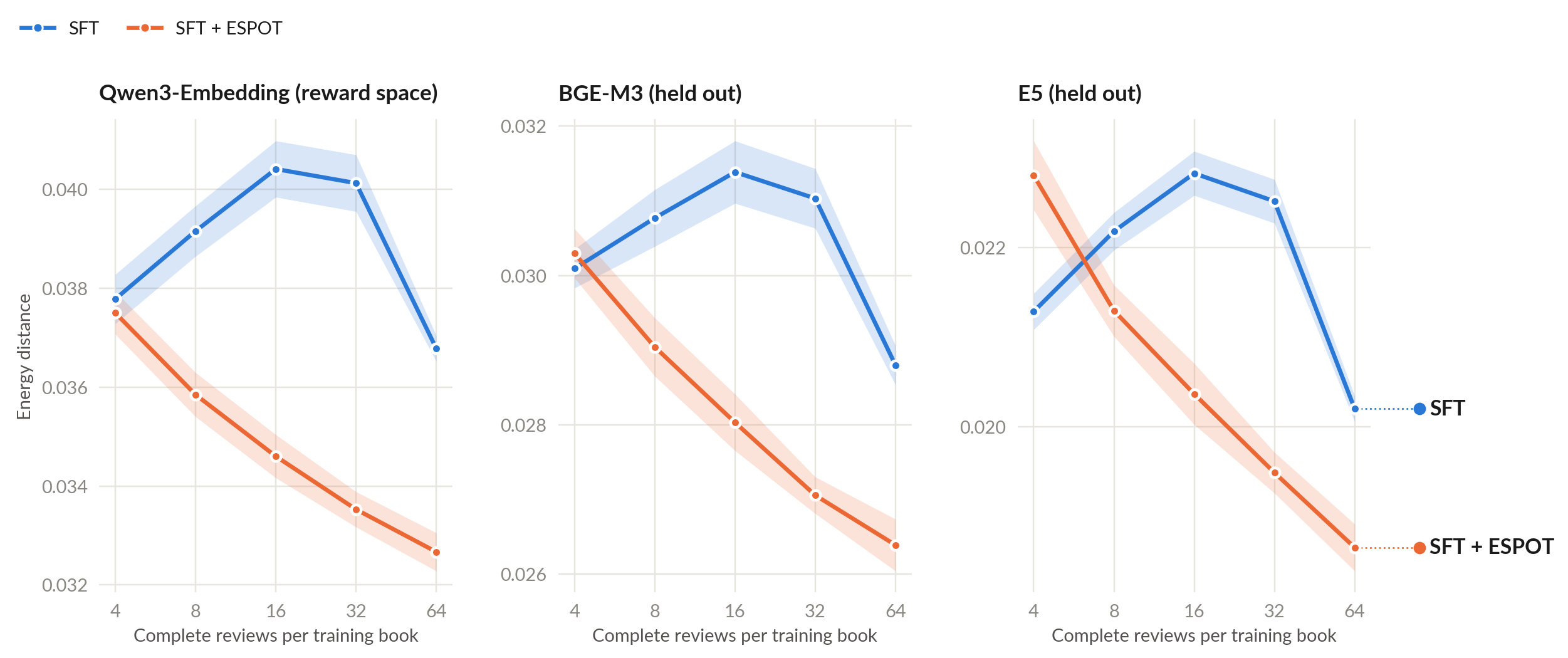}
    \caption{Text energy distance across incomplete-review training
      budgets under Qwen3-Embedding, BGE-M3, and E5. Lower values indicate
      better alignment.} 
    \label{fig:incomplete-budget}
\end{figure}

\paragraph{Learning from incomplete reviews}
In the \emph{incomplete data} setting, both SFT and ESPOT have
access to all 64 ratings and $n \in \{4,8,16,32,64\}$ 
reviews per training
book. \footnote{At $n=64$ there are no rating-only records, so the
two conditions share the same models.}
SFT trains the model to predict both the rating and the review for the $n$
complete records and only the rating for the 
remaining $64-n$ records. ESPOT uses all 64 ratings to match the
distribution of ratings, and the $n$ 
reviews to match the
distribution of review  content
within each rating category. 
In Figure~\ref{fig:incomplete-budget} we plot the energy distance between the embeddings of the model and human
reviews for 
 the
 \emph{incomplete} setting. For all three encoders,  the distance of SFT reviews first rises for $n=4$ to $n=16$, and begins to fall for $n\geq 32$. In contrast, for all three encoders,
the performance of 
SFT+ESPOT 
improves steadily with the budget $n$, and
lies below SFT for 
$n\geq8$. 
Since each SFT+ESPOT model starts from the corresponding SFT model, ESPOT does not
merely avoid  deterioration associated with SFT -- it  corrects for it. 

\begin{figure}[t!]
    \centering
    \includegraphics[width=.8\linewidth]{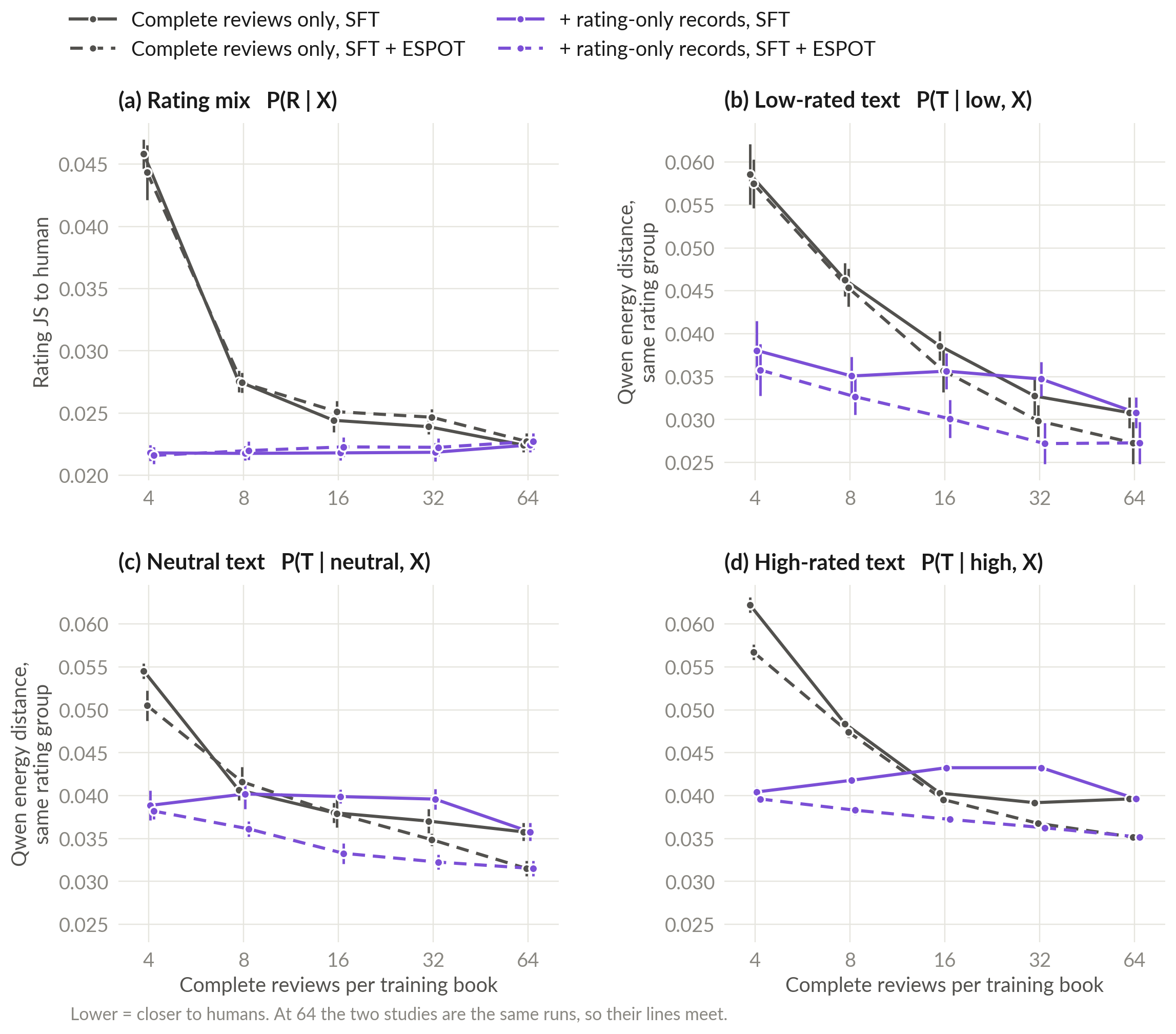}
    \caption{Rating alignment and text alignment within rating groups
      across review budgets, for the complete and incomplete
      conditions. (a)~Jensen--Shannon divergence between the generated and
      human rating distributions of each book. (b)--(d)~Text energy
      distance under Qwen3-Embedding between generated and human reviews
      with the same rating, for low, neutral and high ratings. Gray:
      complete condition; purple: incomplete condition; solid: SFT;
      dashed: SFT+ESPOT. Points are means over replicates with 95\%
      $t$-intervals. The horizontal axis is logarithmic. Lower values
      indicate better alignment.} 
    \label{fig:rating_distance}
\end{figure}

Comparing the results for the \emph{complete data} and \emph{incomplete
  data} setting for the budget $n=4$
reveals an interesting effect: adding rating-only records lowers the
Qwen3-Embedding energy distance from 0.059 to 0.038 for SFT, and from
0.055 to 0.038 for SFT+ESPOT, even though both conditions contain the same
four review texts per book. 
A possible explanation  is that the additional
ratings improve the rating distribution, and this indirectly 
 affects the energy 
distance of the review embeddings because reviews corresponding to  different ratings differ in content.
Panel~(a) in Figure~\ref{fig:rating_distance} is consistent with this
observation: JS divergence between the model and human rating distributions is approximately 0.045 when only $n = 4$ ratings are available, and is  
0.022 
when all $64$ ratings are available.
Panels (b)--(d) compare
the energy distance for review embeddings 
within the same rating 
category --
note that 
the rating distribution doesn't play any role in these results. 
And, the energy distance 
drops for each category, i.e. 
the additional rating  
information modifies the model reviews for each rating category.
Our hypothesis explaining this observation is as follows.  
A pre-trained model has vaguely learned how humans write reviews. The additional information it needs is how the book was received overall, i.e. the distribution of the ratings. 
For example, a  two-star review for a book that most readers loved tends to argue against the consensus (e.g. ``I know everyone loves this, but\ldots''), 
whereas a two-star review of a
book most readers disliked tends to confirm it. 
A model that has learned a very accurate rating distribution 
from 64 ratings per book 
is better at predicting whether a held-out book is widely loved or not, hence able to write an appropriate two-star review. 
Similar effects are well documented in multitask learning, where
supervision on an auxiliary task improves a related task through shared
representation~\citep{caruana1997multitask}, and in fine-tuned language
models, where training on one set of tasks improves performance on others 
\citep{wei2022finetuned}. 

Together, these results show a practical advantage of training on 
distributional objectives that are kept separate. When ratings are
plentiful but written reviews are scarce, ESPOT uses the extra ratings to
fix the rating distribution without harming the text, whereas folding the
same records into the SFT objective can degrade the text that the model
writes. 


\section{Discussion}\label{sec:discussion}
Our goal is to fine-tune a generative model to ensure that the distribution of its output matches the distribution of
human responses. Our results show that the distributional objective adds value beyond imitation learning. In our experiments with the Goodreads dataset, the distribution of ESPOT 
generated reviews is closer to the human response
distribution, and the gains  
are robust across different 
embedding models, rating categories, genres, and 
most books. A second take-away message concerns data: ESPOT continues to improve as more data become available. Moreover, by modeling each alignment component separately, ESPOT can use abundant partial feedback, such as ratings
without reviews, whereas SFT trained on the same records can move further
from the human distribution.   

These findings have implications for the broader issue of LLM
alignment. Preference-based post-training rewards individual responses
according to learned human preferences, and can lead to mode collapse by
concentrating probability on high-reward responses rather than reproducing
the frequencies observed in a target
population~\citep{casper2023open}. Such concentration can be desirable
when one answer is right, but not when the model is 
meant to represent a population response, 
as is the case when one uses
synthetic survey respondents, simulated customers, or
agent-based models of a population. Our results suggest that these use
cases require a different objective, one that rewards a response for being
close to human responses and, at the same time, different from the other
generated responses. This finding connects to pluralistic alignment, which
asks a model to reflect the range of views in a population rather than a
single averaged view~\citep{sorensen2024roadmap}. ESPOT pursues this goal
using standard GRPO and requires only samples of human responses, not a
learned reward model. It can therefore be used in existing post-training pipelines. 

Several research directions remain open. The first concerns the distributional target itself. ESPOT's distribution alignment is determined by the
postprocessing maps, and alignment in an embedding space need not imply
alignment on every attribute. Natural next steps include 
extending alignment to joint distributions of 
several response attributes,
guidelines for selecting representations, and understanding how many
human responses per prompt are needed. Another dimension that needs to be explored is model
capability. All our experiments use a single small instruction-tuned
model, and it remains open whether it is easier or harder for larger models 
to
match the human distribution. Prior evidence is 
inconclusive in this regard.
Zero-shot survey responses drift toward a uniform distribution regardless of
the model size~\citep{dominguezolmedo2024questioning}, while fine-tuned survey
simulators gain little from a larger model~\citep{CLA25}. Answering these
questions would help establish distributional fidelity as a standard goal
of LLM post-training, particularly when models are meant to represent
populations rather than produce a single best answer.


\section*{Acknowledgements}

The research is partially supported by the National Science Foundation grants DMS-2413812, DMS-2515679 and DMS-2544147, ONR grant N000142312374. We acknowledge computing resources from Columbia University's Shared Research Computing Facility and the NYU IT High Performance Computing resources, services, and staff expertise. We used AI assistants to polish the writing and to help code generation, including data cleaning and experiment configuration. All AI-assisted text and results were reviewed by the authors. 



{
\bibliographystyle{ims}
\bibliography{bib}
}

\appendix

\section{Proof of Lemma~\ref{lem-policy-gradient}}\label{sec-lem-policy-gradient-proof}

Fix a prompt $\prompt$. Let $\synoutput$ and $\synoutput'$ be independent full responses drawn from $\distpi_{\parameter}(\prompt)$, and let $\rawoutput\sim\distP_{\mathrm{raw}}(\prompt)$ be a human response independent of both. The postprocessing map $\postprocessing$ and the human distribution $\distP_{\mathrm{raw}}(\prompt)$ remain fixed throughout differentiation.

We differentiate the two terms of the energy-score objective in \eqref{eqn-objective} separately. By the given assumption and log-derivative identity, the generated--human term satisfies
\[
        \nabla_{\parameter} \EE_{\substack{ \synoutput\sim\distpi_{\parameter}(\prompt)\\ \rawoutput\sim\distP_{\mathrm{raw}}(\prompt) }} \left[ -\distance_{\postprocessing}(\synoutput,\rawoutput) \right] = -\EE_{\substack{ \synoutput\sim\distpi_{\parameter}(\prompt)\\ \rawoutput\sim\distP_{\mathrm{raw}}(\prompt) }} \left[ \distance_{\postprocessing}(\synoutput,\rawoutput) \nabla_{\parameter} \log\distpi_{\parameter}(\synoutput\mid\prompt) \right].
\]
Only the model probability contributes to this derivative; neither the human response distribution nor the distance function depends on $\parameter$.

For the generated--generated term, both responses are sampled from the parameter-dependent model distribution. Differentiating their joint probability therefore gives
\[
    \begin{aligned}
        &\nabla_{\parameter}
        \left\{
            \frac12
            \EE_{\synoutput,\synoutput'\sim\distpi_{\parameter}(\prompt)}
            \left[
                \distance_{\postprocessing}(\synoutput,\synoutput')
            \right]
        \right\}\\
        &\qquad=
        \frac12
        \EE_{\synoutput,\synoutput'\sim\distpi_{\parameter}(\prompt)}
        \Bigl[
            \distance_{\postprocessing}(\synoutput,\synoutput')
            \Bigl(
                \nabla_{\parameter}
                \log\distpi_{\parameter}(\synoutput\mid\prompt)
                +
                \nabla_{\parameter}
                \log\distpi_{\parameter}(\synoutput'\mid\prompt)
            \Bigr)
        \Bigr]\\
        &\qquad=
        \EE_{\synoutput,\synoutput'\sim\distpi_{\parameter}(\prompt)}
        \left[
            \distance_{\postprocessing}(\synoutput,\synoutput')
            \nabla_{\parameter}
            \log\distpi_{\parameter}(\synoutput\mid\prompt)
        \right].
    \end{aligned}
\]
The final equality follows because $\synoutput$ and $\synoutput'$ are identically distributed and $\distance_{\postprocessing}(\synoutput,\synoutput') =\distance_{\postprocessing}(\synoutput',\synoutput)$. Combining these derivatives and taking the conditional expectations over $\synoutput'$ and $\rawoutput$, the coefficient multiplying $\nabla_{\parameter}\log\distpi_{\parameter}(\synoutput\mid\prompt)$ is
\[
    \EE_{\synoutput'\sim\distpi_{\parameter}(\prompt)} \left[ \distance_{\postprocessing}(\synoutput,\synoutput') \right] - \EE_{\rawoutput\sim\distP_{\mathrm{raw}}(\prompt)} \left[ \distance_{\postprocessing}(\synoutput,\rawoutput) \right] = \advantage(\parameter,\prompt,\synoutput),
\]
by \eqref{eq:policy_gradient_adv}. Finally, averaging over $\prompt\sim\distrho$ and interchanging differentiation with this expectation yields
\[
    \nabla_{\parameter}\objective(\parameter) = \EE_{\prompt\sim\distrho} \EE_{\synoutput\sim\distpi_{\parameter}(\prompt)} \left[ \advantage(\parameter,\prompt,\synoutput) \nabla_{\parameter} \log\distpi_{\parameter}(\synoutput\mid\prompt) \right],
\]
which proves \eqref{eqn-policy-gradient}.

\section{Goodreads Experiment}\label{app:goodreads}
\subsection{Dataset Description and Data Cleaning Procedure}
\label{app:goodreads-data}

This appendix describes how the Goodreads training and evaluation data are built: the source data (\Cref{app:goodreads-source}); book- and review-level filtering (\Cref{app:goodreads-metadata}); the fixed 64-review panels, the train--test split, and the review budgets and incomplete observations used in training (\Cref{app:goodreads-panels}). \Cref{tab:goodreads-cleaning-settings} collects the numerical settings.

\begin{table}[tbp]
\centering
\caption{Data-cleaning and panel-construction settings.}
\label{tab:goodreads-cleaning-settings}
\small
\begin{tabular}{p{0.45\linewidth}p{0.47\linewidth}}
\hline
Setting & Value or rule \\
\hline
Rating groups & low (1--2 stars), neutral (3), high (4--5) \\
Minimum cleaned description length & 80 characters \\
Book-language fallback (fastText) & English top label; score $\geq 0.55$ \\
Review-language filter (fastText) & English top label; score $\geq 0.60$ \\
Minimum cleaned review length & 8 whitespace-delimited words \\
Maximum review length & 512 Qwen2.5 tokens; longer reviews discarded \\
Reviews per book (fixed panel) & 64 \\
Train / test books (cross-genre) & 3{,}000 / 750 (80/20 split) \\
Evaluated test books & 200 \\
Genre evaluation panels & 200 books each (poetry: 123) \\
\hline
\end{tabular}
\end{table}

\subsubsection{Source data and units of observation}
\label{app:goodreads-source}

We use book metadata and reader reviews from the Goodreads Book Graph
\citep{WMNM19}, collected from public Goodreads shelves in late 2017. The release provides anonymized user and review identifiers and eight genre subsets: Children; Comics \& Graphic; Fantasy \& Paranormal; History \& Biography; Mystery, Thriller \& Crime; Poetry; Romance; and Young Adult. These subsets are not mutually exclusive: a book may appear in multiple genres.

To reduce sparsity in the lower-rating categories, we group the original star ratings into three categories: 1--2 stars, 3 stars, and 4--5 stars. A complete human response for book $j$ is represented as $\rawoutput_{j,\ell}=(R_{j\ell},T_{j\ell})$,  where $R_{j\ell}$ denotes the grouped rating and $T_{j\ell}$ the cleaned review text of the $\ell$-th review of book $j$, $\ell=1,\dots,64$.  The prompt for book $j$ is rendered from the metadata of its canonical item (\Cref{app:goodreads-metadata}) using the template in \Cref{fig:goodreads-prompt-preview}; human reviews and aggregate ratings never enter the prompt. The same JSON format serves as the SFT target for complete records. Incomplete observations are created from complete records by withholding $T_{j\ell}$ and keeping $R_{j\ell}$; they are not naturally text-free ratings. 

\begin{figure}[tbp]
\centering
\fbox{%
\begin{minipage}{0.94\linewidth}
\small\raggedright
\textbf{System message}\\
Write one realistic Goodreads-style user review. Return exactly one valid JSON object with fields in this order: review\_rating\_group and review\_text. The rating group must be low, neutral, or high, where low means 1--2 stars, neutral means 3 stars, and high means 4--5 stars. Return no Markdown or extra text.

\medskip
\textbf{User message}\\
\texttt{\#\#\# Book Information}\\
\texttt{Title: <book title>}\\
\texttt{Author(s): <author names>}\\
\texttt{Publication year: <year>}\\
\texttt{Publisher: <publisher>}\\
\texttt{Description: <cleaned book description>}\\[4pt]
\texttt{\#\#\# Task}\\
\texttt{Generate one realistic Goodreads reader response for this book. Return only:}\\
\texttt{\{"review\_rating\_group": "<low, neutral, or high>",}\\
\texttt{\ "review\_text": "<nonempty review prose>"\}}
\end{minipage}}
\caption{Prompt used in training and evaluation, rendered with the Qwen2.5 chat template. Angle-bracketed entries are placeholders. The Author(s), Publication year and Publisher lines are omitted when the field is missing; descriptions are clipped at 4{,}000 characters. Human reviews and aggregate ratings never enter the prompt.}
\label{fig:goodreads-prompt-preview}
\end{figure}
\subsubsection{Book- and review-level filtering}\label{app:goodreads-metadata}

We restrict attention to English books and reviews so that a single tokenizer apply throughout. Filtering proceeds in two stages: books are filtered and separate editions pooled into one item, and the reviews of the retained items are then filtered individually. The same text cleaner is applied to titles, author names, book descriptions, and review texts. It removes HTML entities, replaces HTML line-break and other tags with spaces, collapses consecutive whitespace, and discard leading/trailing whitespace. It does not correct spelling or change letter case.

\paragraph{Book Metadata eligibility}
A book record must have a nonempty book identifier, a title, and a cleaned description of at least 80 characters, so that the prompt gives the model enough context. Author names, publication year, and publisher are included in the prompt when available; missing values in these fields do not cause exclusion. We accept a book when its metadata language code identifies English, including English variants and codes beginning with
\texttt{en-}, and reject it when the code identifies another language. When the code is missing or unspecified, we apply the fastText \texttt{lid.176.ftz} classifier~\citep{joulin2016fasttext} to the concatenated title and description and require English as the top label with a score of at least $0.55$.

Finally, editions that pass the filters above and share a usable Goodreads work identifier are mapped to one item. Reviews of all pooled editions are combined under that one item, and its prompt metadata are taken from the edition with the largest Goodreads text-review count, with ties broken by description length and then by book identifier.

\paragraph{Review texts and ratings eligibility}
Reviews of retained items must then pass the following filters. A review must have nonempty review and user identifiers and a star rating between 1 and 5. Goodreads records a rating of 0 when a reader reviewed or shelved a book without rating it, so such records are excluded. If the same review identifier appears more than once, including in several genre archives, only its first occurrence is kept.

A cleaned review must contain at least eight whitespace-delimited words and at most 512 tokens of review text, measured with the \texttt{Qwen/Qwen2.5-3B-Instruct} tokenizer on the text alone, without the JSON wrapper or prompt. Longer reviews are discarded rather than truncated. This bounds the cost of training and evaluation. 

Furthermore, the \texttt{date\_added} field in the review must contain a parseable date. This is a validity check only: it imposes no date window and does not define a chronological split. Every remaining review is classified with the same fastText model and is kept only if English is the top label with a score of at least $0.60$. This check applies even when the book itself passed the book-language filter.

Moreover, to detect duplicate texts, we replace every run of characters other than \texttt{a--z} and \texttt{0--9} with a space, and collapse whitespace. Reviews whose normalized text is empty are discarded, and when several reviews of the same book share a normalized text, we keep the first one.

Finally, several reviews by the same user, including reviews of the same book, are all retained if they pass the filters above. The unit of observation is a review record rather than a reader, consistent with our target: the distribution of reviews a book receives.

\subsubsection{Fixed panels, train--test split, and review budgets}
\label{app:goodreads-panels}

\paragraph{Fixed 64-review panels}
After filtering, we keep the books with at least 64 eligible reviews. Items with fewer are excluded, so no review is ever duplicated. For items with more than 64 eligible reviews, the panel is a uniform random sample without replacement. Each panel is fixed once drawn and is reused by every training and evaluation step. Heavily reviewed books are therefore kept, but contribute exactly 64 reviews, like every other book.

\paragraph{Train--test split}
We sample by taking the union of the eight genre archives after the filtering above, so a book listed in several archives appears once. A book's genre labels are its archive memberships together with the positive labels in the Goodreads genre-tag file, which adds two broad labels, fiction and non-fiction that do not appear in the downloadable archive online. Most books carry multiple labels (3{,}699 of the 3{,}750 selected books), so each book receives one primary label and sampling is stratified on this primary label.  We estimate the number of eligible books in each stratum from a random sample of candidate books and allocate the 3{,}750 books across strata in proportion to these estimates. Within each stratum, books are then drawn at random and split 80/20 into training and test sets, giving exactly 3{,}000 training books.

This gives 3{,}000 training books (192{,}000 review records) and 750 test books (48{,}000 records). Training and test books are disjoint at the work level, so no edition of a test book is used in training; 56 normalized review texts occur in both splits and are retained. Because of evaluation cost, all reported results use a fixed subset of 200 of the 750 test books. For reporting (\Cref{tab:goodreads-panel-stats}), books whose primary label is fiction or non-fiction are assigned to the eight archive labels, which is the label they would have received without the two broad tags.

\paragraph{Review budgets and incomplete observations}\label{app:goodreads-budgets}
To vary the amount of human data, each training book keeps only $n$ of its 64 panel reviews as complete records, for $n \in \{4, 8, 16, 32, 64\}$, giving $3{,}000\,n$ complete training records at budget $n$. The subsets are nested and drawn without looking at ratings, ie. for each book, the 32 reviews are a uniform random sample of its 64, the 16 a uniform random sample of those 32, and so on down to 4. Each replicate uses its own selection seed, so the 10 replicates use different reviews. Since the draw was not stratified by rating, many books have no review of some rating group at small budgets; at $n=4$ roughly two thirds of training books have no low-rated text. In the incomplete condition, the remaining $64-n$ reviews of each training book are added as rating-only records $(R_{j\ell}, \varnothing)$, so every training book contributes all 64 ratings at every budget. Replicate $r$ uses the same complete subset in both conditions, so the two conditions differ only in the added ratings. At $n = 64$ there are no rating-only records and the two conditions share the same runs. The SFT target for a rating-only record is given in \Cref{app:goodreads-training}. 

\begin{table}[tbp]
\centering
\small
\begin{tabular}{lrrrrcr}
\toprule
Genre & Train & Test & Evaluated & Train books & Rating mix & Median \\
 & books & books & books & with label & (L/N/H, \%) & words \\
\midrule
Romance & 910 & 232 & 59 & 1{,}962 & 9 / 18 / 73 & 75 \\
Mystery, Thriller \& Crime & 639 & 165 & 49 & 1{,}493 & 11 / 23 / 66 & 64 \\
Fantasy \& Paranormal & 431 & 100 & 24 & 1{,}334 & 10 / 21 / 68 & 65 \\
Young Adult & 428 & 99 & 28 & 1{,}274 & 11 / 21 / 68 & 66 \\
History \& Biography & 357 & 96 & 24 & 904 & 10 / 22 / 68 & 66 \\
Children & 118 & 27 & 8 & 360 & 8 / 21 / 71 & 51 \\
Comics \& Graphic & 92 & 26 & 7 & 262 & 9 / 20 / 71 & 57 \\
Poetry & 25 & 5 & 1 & 62 & 8 / 18 / 74 & 52 \\
\midrule
All & 3{,}000 & 750 & 200 & -- & 10 / 21 / 69 & 66 \\
Evaluation panel (human) & & & 200 & & 10 / 22 / 68 & 66 \\
\bottomrule
\end{tabular}
\caption{Cross-genre data by genre. Each book is counted once, under its primary archive genre; Rating mix (low / neutral / high, \%) and median length (words) are over the 64 panel reviews of the training books.}
\label{tab:goodreads-panel-stats}
\end{table}
             
\subsection{Training Configuration}\label{app:goodreads-training}

All models start from Qwen2.5-3B-Instruct and train LoRA adapters; SFT and ESPOT share the settings in \Cref{tab:goodreads-training-settings}. Training records and
their JSON targets are described in \Cref{app:goodreads-source,app:goodreads-budgets}.

\begin{table}[tbp]
\centering
\caption{Training settings shared by all runs.}
\label{tab:goodreads-training-settings}
\small
\begin{tabular}{p{0.3\linewidth}p{0.62\linewidth}}
\toprule
Setting & Value \\
\midrule
LoRA & rank 8, $\alpha=16$, dropout 0.05, on the query and value projections \\
Precision and optimizer & bf16; AdamW, linear learning-rate decay, no warmup \\
SFT & 1 epoch, learning rate $10^{-5}$, batch of 48 records \\
ESPOT (GRPO) & 2 epochs, learning rate $10^{-6}$, $G = 16$ responses per prompt, $B = 4$ prompts per batch, $\mu = 4$ policy updates per batch (each on 16 of the 64 responses), KL coefficient $\beta = 0$ \\
Rollout sampling & temperature 1.0, top-$p$ 0.95, at most 768 new tokens \\
Reward & $\lambda_{\mathrm{rating}}=0.2$, $\lambda_{\mathrm{text}}=0.8$; Qwen3-Embedding-0.6B, normalized 1{,}024-dimensional embeddings \\
\bottomrule
\end{tabular}
\end{table}

\paragraph{SFT}
The loss is the token-averaged negative log-likelihood of the response tokens with the prompt tokens masked. A complete record's target is the full JSON response followed by an EOS token. A rating-only record's target is only the prefix \texttt{\{"review\_rating\_group": "<group>", "review\_text": "}, without an EOS token, so it supervises the rating group and never teaches the model to prematurely stop. With 48 records per step and one epoch, complete-condition runs take $3{,}000\,n/48$ steps (250 at $n=4$ to 4{,}000 at $n=64$), while every incomplete-condition run takes 4{,}000 steps.

\paragraph{ESPOT reward}
For book $j$, let $y_1,\dots,y_G$ be the generated responses, $r_i$ the rating group of $y_i$, $e_i$ the normalized embedding of its review text, $N_r$ the number of valid responses in rating group $r$, $\hat p_j(r)$ the share of the book's observed human ratings in group $r$, and $\mathcal H_j(r)$ the embeddings of its observed human texts in group $r$. The two components of \eqref{eqn-empirical-energy-advantage}
are
\begin{align*}
&a^{\mathrm{rating}}_i = \hat p_j(r_i) - \frac{N_{r_i}-1}{G-1}, \\
&a^{\mathrm{text}}_i = \frac{1}{N_{r_i}-1}\sum_{k\neq i:\, r_k=r_i}\lVert e_i-e_k\rVert - \frac{1}{\lvert\mathcal H_j(r_i)\rvert}\sum_{h\in\mathcal H_j(r_i)}\lVert e_i-h\rVert .
\end{align*}
The text component is computed only when $N_{r_i}\geq 2$ and $\lvert\mathcal H_j(r_i)\rvert\geq 1$; otherwise it is set to zero and the response is scored by its rating component alone. This happens mainly at small budgets, as we discussed in~\ref{app:goodreads-panels}. Each component is standardized over the responses of the group for which it is defined, and a valid response receives $0.2 z^{\mathrm{rating}}_i + 0.8 z^{\mathrm{text}}_i$. A response that is not valid JSON or whose review exceeds 512 tokens receives a penalty of $-10$. As in standard GRPO, rewards are then centered and scaled within each group of $G$ responses to give advantages. Finally, with $\beta=0$ there is no KL penalty toward the SFT or base model.

\paragraph{Replicates and compute}
Each of the 10 replicates provide random seeds that affect seven independent components: review selection, LoRA initialization, SFT data order, SFT dropout, GRPO prompt order, rollout sampling, and the shuffling of each generation batch across optimizer steps. Replicate $r$ of the incomplete condition reuses the seeds and review subsets of replicate $r$ of the complete condition. Replicates 1--5 of the complete condition were trained on NVIDIA RTX A6000 GPUs; replicates 6--10 of the complete condition and all runs of the incomplete condition were trained on NVIDIA L40S GPUs on a second cluster. Within each condition, all runs of a replicate used one GPU type. Because of scheduler time limits, each run was split into several jobs (about 10 on average on the A6000 cluster), each resuming from the latest checkpoint with its data order and random-number state restored, so restarts do not change the training procedure. Excluding the setup time of these restarts, training took about 1{,}240 GPU-hours in total, about 680 for the complete condition and 560 for the incomplete condition; restarts added roughly a quarter on top of this. Evaluation, including the genre panels, took about 150 GPU-hours.

\subsection{Evaluation Descriptions}\label{app:goodreads-eval}

The stratified panel consists of the 200 held-out test books described in \Cref{app:goodreads-panels}, each with its full panel of 64 human reviews. For the genre analysis we build one panel per genre archive. Each archive is cleaned on its own with the procedure described in \Cref{app:goodreads-metadata,app:goodreads-panels}, with the 200 of the books drawn at random. Poetry has only 147 eligible books, 24 of which are training books, so its panel contains the remaining 123. Genre panels may share books with the stratified panel and with one another. Because every genre is represented in training, these panels test new books within seen genres rather than totally unseen genres.

\paragraph{Review Generation}
Every model receives the prompt in \Cref{fig:goodreads-prompt-preview} and samples with temperature 1.0 and top-$p$ 0.95, with at most 768 new tokens to accommodate for formatting tokens. A response is valid if it parses as a JSON object with a rating group in \{\texttt{low}, \texttt{neutral}, \texttt{high}\} and a nonempty review of at most 512 tokens. For each book we draw 72 responses and, if fewer than 64 are valid, draw further responses in up to six additional rounds; the first 64 valid responses are evaluated. We also report validity rates, which are computed on the first 64 attempts. Invalid responses are rare: in every run at least 95.6\% of the first 64 attempts per book are valid, and SFT+ESPOT is more valid in comparison, as shown in ~\Cref{tab:goodreads-validity}. Every book reached 64 valid responses after the 72 attempts, so discarding invalid responses leaves the evaluated samples essentially unchanged.

\begin{table}[tbp]
\centering
\caption{Share of valid responses among the first 64 attempts per book (\%), mean over the 10 replicates with standard deviation in parentheses. Base is a single model and is evaluated once. At $n=64$ the two conditions share the same models.}
\label{tab:goodreads-validity}
\small
\begin{tabular}{lcccc}
\toprule
 & \multicolumn{2}{c}{Complete} & \multicolumn{2}{c}{Incomplete} \\
\cmidrule(lr){2-3}\cmidrule(lr){4-5}
Budget $n$ & SFT & SFT+ESPOT & SFT & SFT+ESPOT \\
\midrule
4  & 98.9\sdp{0.1} & 99.3\sdp{0.1} & 96.7\sdp{0.2} & 98.7\sdp{0.1} \\
8  & 97.4\sdp{0.1} & 98.8\sdp{0.1} & 96.7\sdp{0.2} & 98.5\sdp{0.1} \\
16 & 96.1\sdp{0.1} & 98.4\sdp{0.1} & 96.8\sdp{0.1} & 98.4\sdp{0.2} \\
32 & 96.2\sdp{0.3} & 98.2\sdp{0.1} & 96.9\sdp{0.1} & 98.2\sdp{0.1} \\
64 & 96.7\sdp{0.3} & 98.0\sdp{0.2} & 96.7\sdp{0.3} & 98.0\sdp{0.2} \\
\midrule
Base & \multicolumn{4}{c}{99.95} \\
\bottomrule
\end{tabular}
\end{table}

\begin{table}[tbp]
\centering
\caption{Frozen models used in evaluation. All embeddings are normalized to unit length. Inputs longer than the maximum length are split into chunks whose outputs are averaged. $^{\dagger}$Each review is prefixed with ``query: '', as E5 requires.}
\label{tab:goodreads-eval-encoders}
\small
\begin{tabular}{@{}llr@{}}
\toprule
Model & Output & Max.\ tokens \\
\midrule
Qwen3-Embedding-0.6B$^{*}$ & 1{,}024-dim embedding & 1{,}536 \\
BGE-M3 & 1{,}024-dim embedding & 8{,}192 \\
E5-large-v2$^{\dagger}$ & 1{,}024-dim embedding & 512 \\
Sentiment classifier & 5 star-class probabilities & 512 \\
Emotion classifier & 28 label probabilities & 512 \\
\bottomrule
\end{tabular}
\end{table}

\paragraph{Metrics}
For a book with generated representations $g_1,\dots,g_M$ and human representations
$h_1,\dots,h_K$ ($M=K=64$), we estimate the energy distance in
\eqref{eqn-energy-distance} by
\[ 
\widehat{\mathcal E} = \frac{2}{MK}\sum_{a,b}\lVert g_a-h_b\rVert - \frac{1}{M(M-1)}\sum_{a\neq a'}\lVert g_a-g_{a'}\rVert - \frac{1}{K(K-1)}\sum_{b\neq b'}\lVert h_b-h_{b'}\rVert ,
\]
which is unbiased and can therefore be slightly negative for an individual book. The same estimator is applied to text embeddings, to sentiment probability vectors and to emotion score vectors. \Cref{tab:goodreads-eval-encoders} lists the frozen models used to represent each review. All text embeddings are normalized to unit length. Rating JS is the Jensen--Shannon divergence between the generated and human rating-group proportions, and rating $W_1$ is the Wasserstein-1 distance between them with the groups placed at 1, 2 and 3. Length $W_1$ compares the distributions of whitespace-delimited word counts. Sentiment $W_1$ compares the average class probabilities over the support $\{1,\dots,5\}$, and emotion $W_1$ is the mean over the 28 labels of the $W_1$ distance between the generated and human score distributions. Human-text perplexity is computed under each model by teacher forcing. The context is the prompt followed by \texttt{\{"review\_rating\_group": "<group>", "review\_text": "} with the human review's own rating group, and only the tokens of the review text are scored. We report $\exp\!\big(\sum \mathrm{NLL} / \sum \text{tokens}\big)$, with both sums taken over all review-text tokens of all human reviews in the panel. Finally, to measure how far training moves the model, we estimate the KL divergence from the base model, $\mathbb{E}_{\prompt} \mathbb{E}_{y\sim\distpi_{\parameter}(\cdot\mid\prompt)} \big[\log \distpi_{\parameter}(y\mid\prompt) - \log \distpi_{\mathrm{base}}(y\mid\prompt)\big]$, with both models sampling at temperature 1.0 and top-$p$ 0.95. Following the usual convention, the expectation is estimated on responses sampled from the fine-tuned model and summing the exact token-level KL divergence over each response.

For the rating-conditional text distance, the energy distance is computed separately for each rating group, using only the generated and human reviews of that group. A book contributes to a group only if it has at least 2 human and at least 4 generated reviews in that group. All 200 books qualify for the high group in most runs, but only about 75 to 135 qualify for the low group, because low-rated reviews are rare in both the human data and the generations.

\paragraph{Aggregation and uncertainty}
Each metric is computed per book and averaged over the books of a panel. For SFT and SFT+ESPOT we report the mean and standard deviation of this book average over the 10 replicates, and 95\% confidence intervals are $t$-intervals over replicates. Differences between SFT+ESPOT and SFT, and between the complete and incomplete conditions, are taken within a replicate before averaging. Base is a single model and is evaluated once.

\subsection{Additional Evaluation Results}\label{app:goodreads-addexp}

This section collects results that support the main text, in the order in which they appear there. \Cref{app:goodreads-addexp-examples} adds the SFT model to the comparison of human and generated reviews in \Cref{fig:illustration} and shows example reviews. \Cref{app:goodreads-addexp-n64} gives robustness checks for the results at 64 complete reviews per training book. \Cref{app:goodreads-addexp-budget} reports every metric at every review budget and the distance of each model from the base model. Unless stated otherwise, results use the stratified panel of 200 held-out books.

\subsubsection{Human and generated reviews}\label{app:goodreads-addexp-examples}

\begin{figure}[tbp]
    \centering
    \includegraphics[width=.6\linewidth]{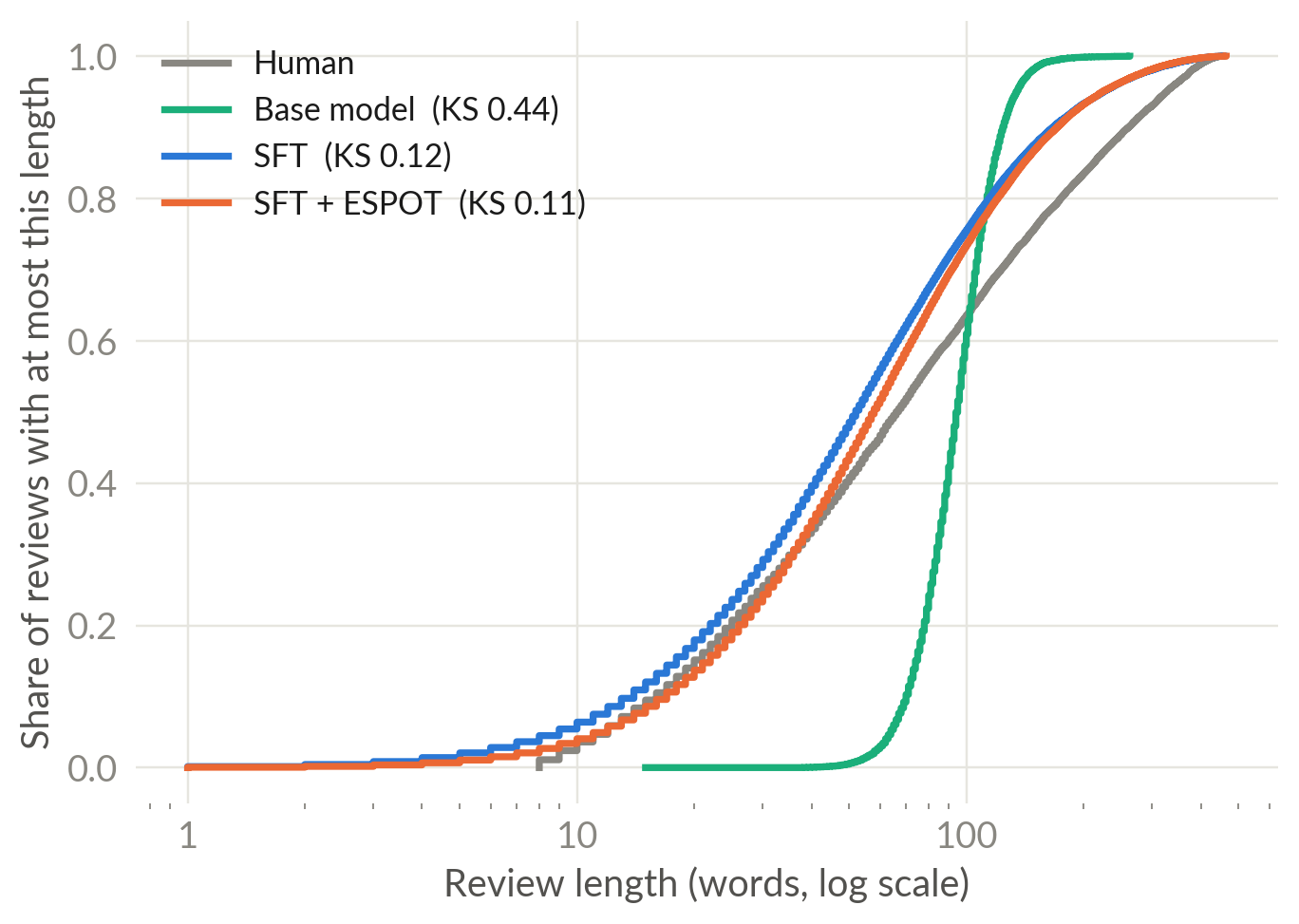}
    \caption{Empirical CDF of review length (words, log scale) on the stratified panel at $n=64$, with the KS distance of each model to the human curve. Same data as \Cref{fig:illustration}(a), with SFT added.}
    \label{fig:app-length-ecdf}
\end{figure}

\begin{figure}[tbp]
    \centering
    \includegraphics[width=\linewidth]{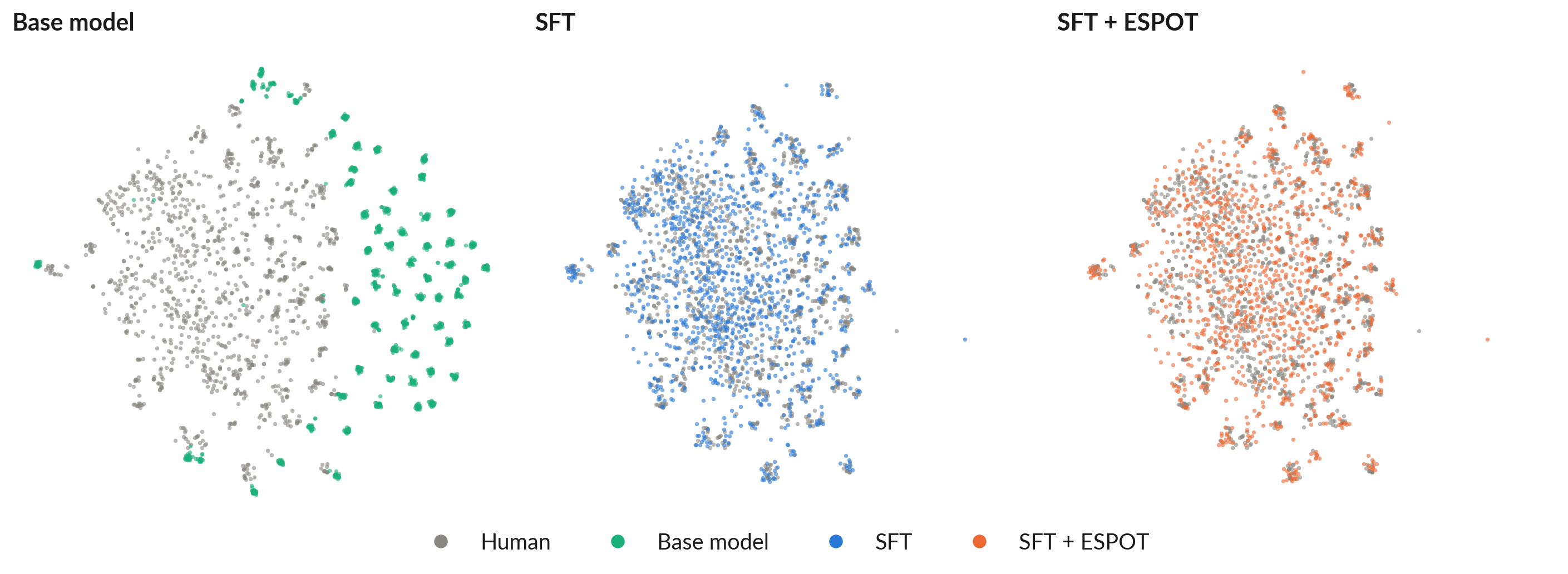}
    \caption{t-SNE of Qwen3-Embedding review embeddings on the stratified panel at $n=64$ (60 books $\times$ 20 reviews), fitted jointly on all sources. Each panel shows one model's reviews over the same human reviews.}
    \label{fig:app-tsne-source}
\end{figure}

\Cref{fig:illustration} compares human reviews with those of the base model and SFT+ESPOT. \Cref{fig:app-length-ecdf,fig:app-tsne-source} add the SFT model. Both fine-tuned models close most of the gap left by the base model in review length and in embedding space, and in the t-SNE map they are hard to tell apart. On a nearest-neighbor mixing score, which is 1 when model and human reviews are indistinguishable in the full embedding space and 0 when they are fully separated, the base model scores 0.02, SFT 0.95 and SFT+ESPOT 0.94. The difference between SFT and SFT+ESPOT is therefore too small to see in a two-dimensional map, and the energy distances in the main text are what measure it. \Cref{tab:goodreads-examples} shows example reviews for one held-out book. The base model writes long, uniformly positive reviews in a promotional tone, whereas the human reviews, and the reviews of both fine-tuned models, vary in length, tone and rating.

\begin{table}[tbp]
\centering
\caption{Two human and two generated reviews for one held-out test book, the graphic-novel adaptation \emph{Interview with the Vampire: Claudia's Story}, at $n=64$. Long reviews are shortened with [\ldots].}
\label{tab:goodreads-examples}
\small
\begin{tabular}{@{}p{0.12\linewidth}p{0.08\linewidth}p{0.72\linewidth}@{}}
\toprule
Source & Rating & Review \\
\midrule
Human & high & Followed the tracks of the movie if you've ever watched it. Great graphic novel all its own. \\
 & high & Fantastic flow. Stunning artwork. It was exciting seeing the familiar story told through Claudia as well as seeing her personal interpretations of her maker Lestat, Armand, and Louis. The Revenant and Theatre des Vampires sequences were my favorites of the piece. An excellent addition to the Vampire Chronicles series. \\
\midrule
Base & high & This adaptation of Interview with the Vampire through Claudia's eyes is a captivating tale. Ashley Marie Witter has skillfully woven a story that introduces an entirely new perspective on one of Anne Rice's most iconic works. [\ldots] I highly recommend this version for fans of the original and those looking for a fresh take on the Vampire Chronicles. \\
 & neutral & This adaptation of Interview with the Vampire offers a fresh take on the story by focusing on Claudia, the young girl who is turned by Lestat. Ashley Marie Witter's prose is vivid and immersive, bringing to life the eerie and compelling world of vampire lore. However, the length and narration style may not appeal to all readers. [\ldots] \\
\midrule
SFT & high & it reads a lot like a woman's journal though each entry is kind of a chapter by itself and they are far from all dialogue filled or chronological it's quite a reading challenge for me but i like the author's penwork and imagination [\ldots] \\
 & high & haha okay that's a total review. I really, really like the characters of this book and I'm loving that they may be killing each other soon. I can't wait to find out what the big story is. \\
\midrule
SFT+ESPOT & high & Worthwhile alternative to Count Lestat's story, this book introduces a terrific side of Claudia as a little girl, and grows just as dark and steeped in imagery as the legend she is based on. \\
 & high & honestly the creepiest \& most messed up book i've ever read. yeah, i enjoyed it at first but it quickly got sick and needed to end. i can't wait to find a copy of Interview and read it again. But for now this will do. \\
\bottomrule
\end{tabular}
\end{table}

\subsubsection{Results at 64 complete reviews per training book}\label{app:goodreads-addexp-n64}

\paragraph{Uncertainty over held-out books}
The standard deviations in \Cref{tab:goodreads-complete64-main} reflect variation across training replicates only, with the 200 test books held fixed. \Cref{tab:goodreads-complete64-bootstrap} accounts for the choice of test books by bootstrap resampling them. The gains in the three text energy distances, length $W_1$ and sentiment energy distance stay above zero in both cases, while the changes in the rating metrics and emotion energy distance cannot be distinguished from zero.

\begin{table}[tbp]
\centering
\small
\begin{tabular}{lrcc}
\toprule
Metric & Improvement (\%) & 95\% CI, books & 95\% CI, books + replicates \\
\midrule
Qwen energy distance & +11.2 & [+9.1, +13.1] & [+8.9, +13.4] \\
BGE-M3 energy distance & +8.4 & [+6.5, +10.1] & [+6.2, +10.4] \\
E5 energy distance & +7.7 & [+6.0, +9.3] & [+5.6, +9.7] \\
Rating JS & $-$1.3 & [$-$3.2, +0.4] & [$-$4.1, +1.2] \\
Rating $W_1$ & $-$1.4 & [$-$2.6, $-$0.3] & [$-$3.4, +0.2] \\
Length $W_1$ & +5.1 & [+3.8, +6.4] & [+3.2, +7.0] \\
Sentiment-vector energy distance & +6.5 & [+2.6, +10.2] & [+0.5, +11.9] \\
Emotion-vector energy distance & $-$0.8 & [$-$5.0, +3.0] & [$-$6.6, +4.5] \\
\bottomrule
\end{tabular}
\caption{Paired bootstrap of the Table~\ref{tab:goodreads-complete64-main} improvements over the 200 held-out books (10{,}000 resamples). Books: the same books are resampled for SFT and SFT+ESPOT.}
\label{tab:goodreads-complete64-bootstrap}
\end{table}

\paragraph{Additional SFT epochs}
SFT+ESPOT trains for three epochs in total, one of SFT followed by two of ESPOT, whereas SFT trains for one. To check that the gain of ESPOT is not simply a result of more training, we continue each of the 10 SFT models for one and two further epochs of SFT, giving models trained for two and three SFT epochs (2+0 and 3+0). The continuation uses the same training records and the same SFT settings as the first epoch. All models are evaluated on the same 200 held-out books with the same generation seeds as in Table~\ref{tab:goodreads-complete64-main}. Table~\ref{tab:goodreads-epoch-ablation-full} reports all metrics, and Table~\ref{tab:goodreads-epoch-ablation-bootstrap} the paired bootstrap comparisons.

Additional SFT changes text alignment only slightly. From one to three SFT epochs, the text energy distance falls by 2.9\%, 3.6\% and 3.4\% under Qwen3-Embedding, BGE-M3 and E5, between a quarter and a half of the reduction achieved by ESPOT (11.2\%, 8.4\% and 7.7\%). At the same number of epochs, SFT+ESPOT is closer to the human reviews than three-epoch SFT under all three encoders in all 10 replicates, by 8.5\%, 5.0\% and 4.4\%. Review length moves in opposite directions: further SFT raises length $W_1$ from 33.15 to 33.78, whereas ESPOT lowers it to 31.44, below three-epoch SFT in every replicate.

On the remaining metrics, additional SFT continues to improve on SFT. From one to three epochs, rating JS falls from 0.0224 to 0.0204, rating $W_1$ from 0.1996 to 0.1897, sentiment-vector energy distance from 0.0249 to 0.0204, emotion-vector energy distance from 0.0195 to 0.0170, and human-text perplexity from 14.672 to 14.528. Three-epoch SFT is better than both SFT and SFT+ESPOT on each of these metrics in at least 9 of the 10 replicates. This is consistent with the comparison in Section~\ref{sec:goodread_experiment}: the likelihood objective keeps refining the rating mix and the classifier-level attributes of the reviews, but these gains do not carry over to the distribution of the review texts themselves, which ESPOT targets directly. The two objectives thus improve different aspects of alignment. 

\begin{table}[ht!]
\centering
\small
\setlength{\tabcolsep}{5pt}
\caption{Alignment with human reviews at 64 complete reviews per training book, by number of SFT and ESPOT epochs. (a) Means across 10 training replicates, standard deviations in parentheses; lower is better and bold marks the lowest mean in each row. 1+0 and 1+2 are the SFT and SFT+ESPOT models of Table~\ref{tab:goodreads-complete64-main}. (b) Percentage improvement $100(\mathrm{reference}-\mathrm{model})/\mathrm{reference}$ for each pair, computed within each replicate, with means and standard deviations across replicates; positive values favor the first model of the pair. $^\dagger$95\% paired bootstrap intervals exclude zero, both over held-out books and over books and training replicates (10{,}000 resamples).}
\label{tab:goodreads-epoch-ablation-full}
\begin{tabular}{lcccc}
\toprule
\multicolumn{5}{l}{\textbf{(a) Distance to human reviews}} \\
\addlinespace[2pt]
Epochs (SFT+ESPOT) & 1+0 (SFT) & 2+0 & 3+0 & 1+2 (SFT+ESPOT) \\
\midrule
\multicolumn{5}{l}{\textit{Text distribution}} \\
Qwen energy distance $\downarrow$ & 0.0368\sdp{0.0004} & 0.0362\sdp{0.0005} & 0.0357\sdp{0.0006} & \textbf{0.0327}\sdp{0.0005} \\
BGE-M3 energy distance $\downarrow$ & 0.0288\sdp{0.0004} & 0.0282\sdp{0.0003} & 0.0278\sdp{0.0004} & \textbf{0.0264}\sdp{0.0005} \\
E5 energy distance $\downarrow$ & 0.0202\sdp{0.0002} & 0.0199\sdp{0.0003} & 0.0195\sdp{0.0003} & \textbf{0.0186}\sdp{0.0004} \\
Human-text perplexity $\downarrow$ & 14.672\sdp{0.004} & 14.573\sdp{0.001} & \textbf{14.528}\sdp{0.002} & 14.700\sdp{0.006} \\
\addlinespace[3pt]
\multicolumn{5}{l}{\textit{Rating and length}} \\
Rating JS $\downarrow$ & 0.0224\sdp{0.0008} & 0.0213\sdp{0.0008} & \textbf{0.0204}\sdp{0.0007} & 0.0227\sdp{0.0009} \\
Rating $W_1$ $\downarrow$ & 0.1996\sdp{0.0041} & 0.1949\sdp{0.0044} & \textbf{0.1897}\sdp{0.0040} & 0.2024\sdp{0.0056} \\
Length $W_1$ $\downarrow$ & 33.15\sdp{0.39} & 33.57\sdp{0.55} & 33.78\sdp{0.56} & \textbf{31.44}\sdp{0.45} \\
\addlinespace[3pt]
\multicolumn{5}{l}{\textit{Interpretable attributes}} \\
Sentiment-vector energy distance $\downarrow$ & 0.0249\sdp{0.0016} & 0.0219\sdp{0.0017} & \textbf{0.0204}\sdp{0.0009} & 0.0232\sdp{0.0016} \\
Emotion-vector energy distance $\downarrow$ & 0.0195\sdp{0.0011} & 0.0182\sdp{0.0010} & \textbf{0.0170}\sdp{0.0009} & 0.0196\sdp{0.0010} \\
\midrule
\multicolumn{5}{l}{\textbf{(b) Improvement (\%)}} \\
\addlinespace[2pt]
Model vs reference & 2+0 vs 1+0 & 3+0 vs 1+0 & 1+2 vs 1+0 & 1+2 vs 3+0 \\
\midrule
\multicolumn{5}{l}{\textit{Text distribution}} \\
Qwen energy distance & $+1.5$\sdp{1.9} & $+2.9^\dagger$\sdp{2.0} & $+11.2^\dagger$\sdp{1.4} & $+8.5^\dagger$\sdp{2.1} \\
BGE-M3 energy distance & $+2.1^\dagger$\sdp{1.6} & $+3.6^\dagger$\sdp{1.8} & $+8.4^\dagger$\sdp{1.6} & $+5.0^\dagger$\sdp{1.9} \\
E5 energy distance & $+1.6$\sdp{2.1} & $+3.4^\dagger$\sdp{2.0} & $+7.7^\dagger$\sdp{1.8} & $+4.4^\dagger$\sdp{2.3} \\
Human-text perplexity & $+0.68^\dagger$\sdp{0.03} & $+0.98^\dagger$\sdp{0.03} & $-0.19^\dagger$\sdp{0.02} & $-1.18^\dagger$\sdp{0.04} \\
\addlinespace[3pt]
\multicolumn{5}{l}{\textit{Rating and length}} \\
Rating JS & $+5.2^\dagger$\sdp{1.9} & $+9.0^\dagger$\sdp{2.6} & $-1.3$\sdp{2.6} & $-11.4^\dagger$\sdp{2.6} \\
Rating $W_1$ & $+2.3^\dagger$\sdp{0.9} & $+5.0^\dagger$\sdp{1.2} & $-1.4$\sdp{1.9} & $-6.7^\dagger$\sdp{1.7} \\
Length $W_1$ & $-1.3$\sdp{2.3} & $-1.9$\sdp{1.6} & $+5.1^\dagger$\sdp{1.6} & $+6.9^\dagger$\sdp{1.8} \\
\addlinespace[3pt]
\multicolumn{5}{l}{\textit{Interpretable attributes}} \\
Sentiment-vector energy distance & $+11.7^\dagger$\sdp{5.6} & $+17.6^\dagger$\sdp{3.1} & $+6.5^\dagger$\sdp{5.3} & $-13.7^\dagger$\sdp{7.6} \\
Emotion-vector energy distance & $+6.4^\dagger$\sdp{4.2} & $+12.4^\dagger$\sdp{2.3} & $-0.8$\sdp{3.6} & $-15.2^\dagger$\sdp{5.2} \\
\bottomrule
\end{tabular}
\end{table}

\begin{table}[ht!]
\centering
\small
\setlength{\tabcolsep}{5pt}
\caption{Paired bootstrap comparisons for the epoch ablation at 64 complete reviews per training book (Table~\ref{tab:goodreads-epoch-ablation-full}). Improvement is $100(\mathrm{reference}-\mathrm{model})/\mathrm{reference}$, computed within each replicate and averaged over the 10 replicates; positive values favor the first model of the pair. Intervals are 95\% percentile intervals of the pooled improvement from 10{,}000 paired resamples of the held-out books (replicates fixed), and of the books and training replicates jointly. ``Replicates'' counts the replicates in which the first model is better. $^\dagger$Both intervals exclude zero.}
\label{tab:goodreads-epoch-ablation-bootstrap}
\begin{tabular}{lcccc}
\toprule
Metric & Improvement (\%) & 95\% CI, books & 95\% CI, books \& replicates & Replicates \\
\midrule
\multicolumn{5}{l}{\textbf{(a) SFT+ESPOT (1+2) vs three-epoch SFT (3+0)}} \\
Qwen energy distance & $+8.5^\dagger$ & [$+6.1$, $+10.9$] & [$+5.7$, $+11.3$] & 10/10 \\
BGE-M3 energy distance & $+5.0^\dagger$ & [$+2.6$, $+7.2$] & [$+2.3$, $+7.7$] & 10/10 \\
E5 energy distance & $+4.4^\dagger$ & [$+2.4$, $+6.4$] & [$+1.8$, $+7.0$] & 10/10 \\
Human-text perplexity & $-1.18^\dagger$ & [$-1.24$, $-1.13$] & [$-1.24$, $-1.13$] & 0/10 \\
Rating JS & $-11.4^\dagger$ & [$-16.4$, $-6.7$] & [$-17.0$, $-6.2$] & 0/10 \\
Rating $W_1$ & $-6.7^\dagger$ & [$-9.8$, $-3.9$] & [$-10.1$, $-3.5$] & 0/10 \\
Length $W_1$ & $+6.9^\dagger$ & [$+5.3$, $+8.5$] & [$+4.6$, $+9.1$] & 10/10 \\
Sentiment-vector energy distance & $-13.7^\dagger$ & [$-22.5$, $-5.2$] & [$-24.7$, $-3.7$] & 1/10 \\
Emotion-vector energy distance & $-15.2^\dagger$ & [$-21.5$, $-9.0$] & [$-23.6$, $-7.2$] & 0/10 \\
\midrule
\multicolumn{5}{l}{\textbf{(b) Three-epoch SFT (3+0) vs SFT (1+0)}} \\
Qwen energy distance & $+2.9^\dagger$ & [$+1.5$, $+4.3$] & [$+0.9$, $+4.9$] & 9/10 \\
BGE-M3 energy distance & $+3.6^\dagger$ & [$+2.2$, $+4.9$] & [$+1.6$, $+5.5$] & 10/10 \\
E5 energy distance & $+3.4^\dagger$ & [$+2.1$, $+4.7$] & [$+1.4$, $+5.4$] & 10/10 \\
Human-text perplexity & $+0.98^\dagger$ & [$+0.94$, $+1.03$] & [$+0.93$, $+1.03$] & 10/10 \\
Rating JS & $+9.0^\dagger$ & [$+5.4$, $+12.7$] & [$+5.0$, $+13.4$] & 10/10 \\
Rating $W_1$ & $+5.0^\dagger$ & [$+2.4$, $+7.4$] & [$+2.3$, $+7.8$] & 10/10 \\
Length $W_1$ & $-1.9$ & [$-3.3$, $-0.5$] & [$-3.9$, $+0.2$] & 2/10 \\
Sentiment-vector energy distance & $+17.6^\dagger$ & [$+12.1$, $+23.2$] & [$+11.1$, $+23.9$] & 10/10 \\
Emotion-vector energy distance & $+12.4^\dagger$ & [$+7.4$, $+17.3$] & [$+6.3$, $+18.3$] & 10/10 \\
\midrule
\multicolumn{5}{l}{\textbf{(c) Two-epoch SFT (2+0) vs SFT (1+0)}} \\
Qwen energy distance & $+1.5$ & [$+0.3$, $+2.7$] & [$-0.4$, $+3.3$] & 9/10 \\
BGE-M3 energy distance & $+2.1^\dagger$ & [$+1.0$, $+3.3$] & [$+0.5$, $+3.8$] & 9/10 \\
E5 energy distance & $+1.6$ & [$+0.4$, $+2.7$] & [$-0.3$, $+3.4$] & 8/10 \\
Human-text perplexity & $+0.68^\dagger$ & [$+0.65$, $+0.71$] & [$+0.64$, $+0.71$] & 10/10 \\
Rating JS & $+5.2^\dagger$ & [$+2.4$, $+8.1$] & [$+2.0$, $+8.6$] & 10/10 \\
Rating $W_1$ & $+2.3^\dagger$ & [$+0.4$, $+4.2$] & [$+0.2$, $+4.4$] & 10/10 \\
Length $W_1$ & $-1.3$ & [$-2.7$, $+0.0$] & [$-3.5$, $+0.9$] & 3/10 \\
Sentiment-vector energy distance & $+11.7^\dagger$ & [$+7.7$, $+15.9$] & [$+5.8$, $+17.6$] & 10/10 \\
Emotion-vector energy distance & $+6.4^\dagger$ & [$+2.1$, $+11.1$] & [$+0.3$, $+12.7$] & 10/10 \\
\bottomrule
\end{tabular}
\end{table}

\begin{figure}[tbp]
    \centering
    \includegraphics[width=\linewidth]{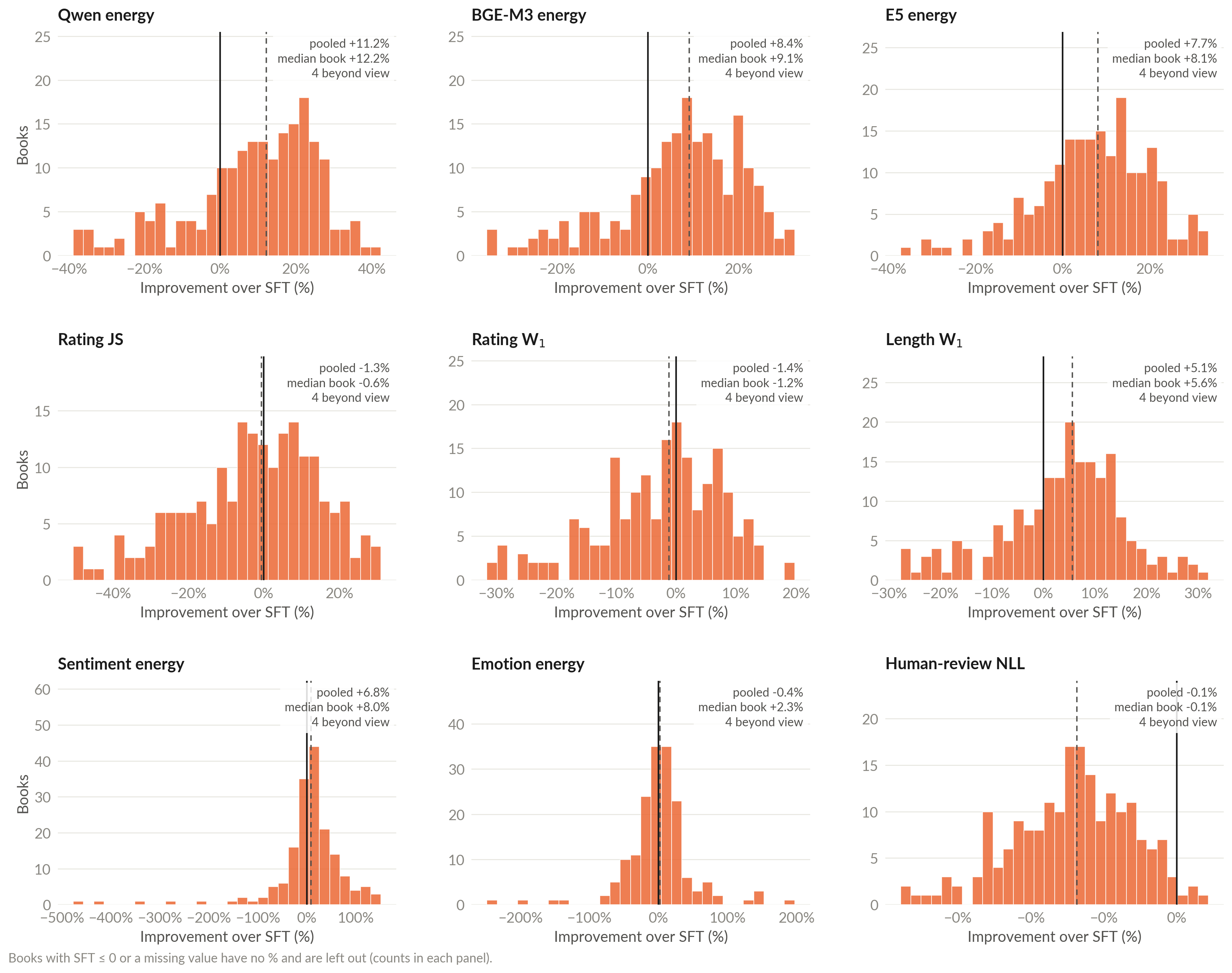}
    \caption{Per-book improvement of SFT+ESPOT over SFT at $n=64$ for every metric of \Cref{tab:goodreads-complete64-main}, in percent of the SFT value (positive values favor SFT+ESPOT), averaged over the 10 replicates. The SFT value in the denominator is floored at the 5th percentile of SFT values across books (floor and number of books affected shown in each panel). Solid line: no change; dashed line: median book. ``Pooled'' is the change in the panel average reported in \Cref{tab:goodreads-complete64-main}.}
    \label{fig:app-book-hist-all}
\end{figure}

\begin{figure}[tbp]
    \centering
    \includegraphics[width=\linewidth]{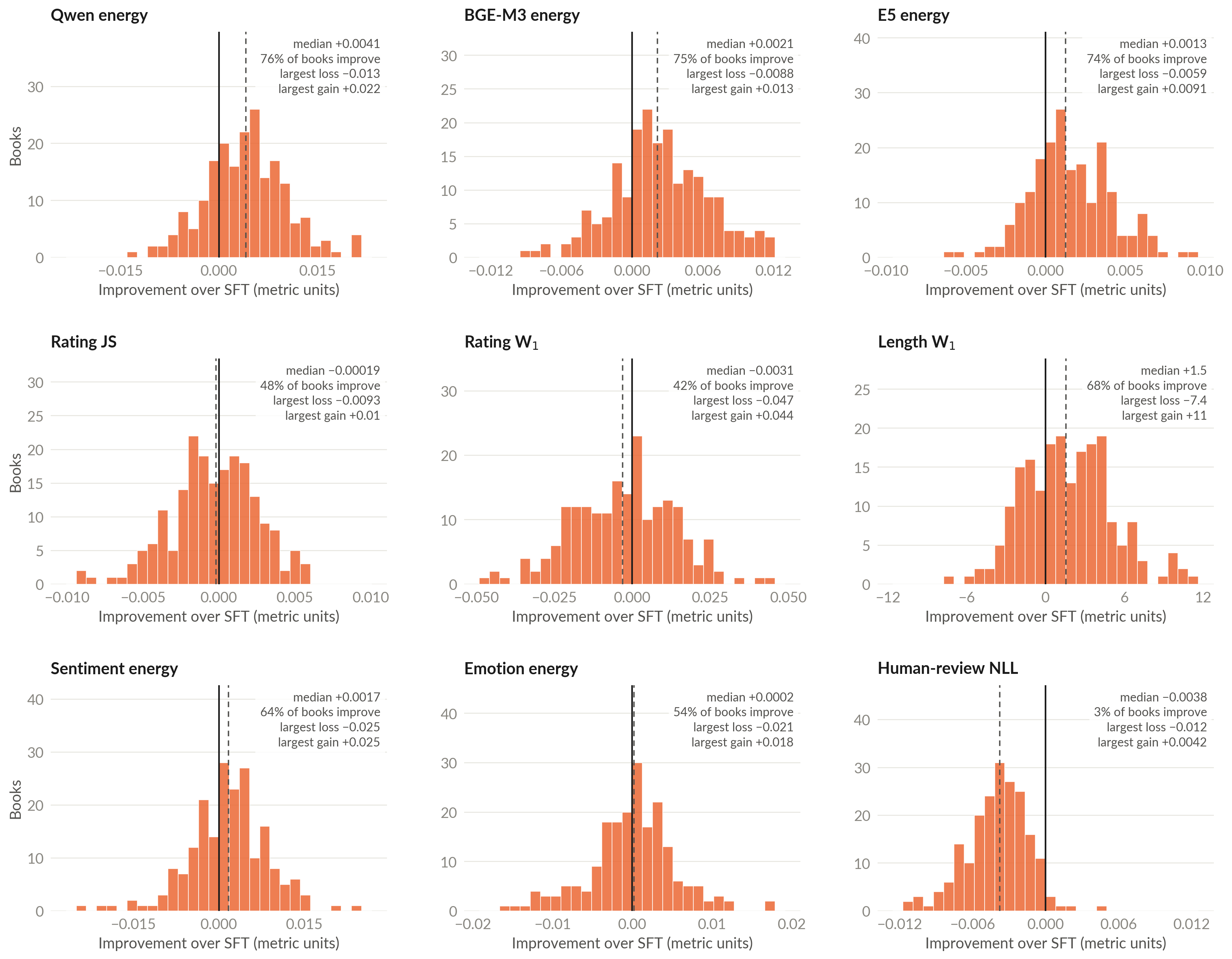}
    \caption{Per-book improvement of SFT+ESPOT over SFT at $n=64$ for every metric of \Cref{tab:goodreads-complete64-main}, in each metric's own units (SFT minus SFT+ESPOT, so positive values favor SFT+ESPOT), averaged over the 10 replicates. Solid line: no change; dashed line: median book. Same data as \Cref{fig:app-book-hist-all}.}
    \label{fig:app-book-hist-abs}
\end{figure}

\paragraph{Per-book changes}
\Cref{fig:hist-comparison} shows, for each held-out book, the improvement of SFT+ESPOT over SFT in text energy distance as a percentage of the SFT value. \Cref{fig:app-book-hist-all} extends this view to every metric of \Cref{tab:goodreads-complete64-main}, and \Cref{fig:app-book-hist-abs} shows the same changes in each metric's own units.

A percentage is unstable when the SFT value of a book is close to zero, which happens for some books, especially for the sentiment and emotion distances. In \Cref{fig:app-book-hist-all} we therefore floor the denominator at the 5th percentile of the SFT values across books, which affects about 10 of the 200 books per metric. The floor only shrinks the percentage of these books toward zero. It does not change the sign of any book's change, the share of books that improve, or the pooled change in the panel average reported in \Cref{tab:goodreads-complete64-main}. Books whose SFT value is zero or negative have no percentage and are left out. The absolute view in \Cref{fig:app-book-hist-abs} needs no such adjustment.

For the three text energy distances, the median book improves by 8\% to 12\%, and 74\% to 76\% of books improve. In absolute units, the largest gain under each encoder is larger than the largest loss. Among the other metrics, 68\% of books improve in length $W_1$ and 64\% in sentiment energy distance, with median gains of 5.6\% and 8.0\%. Emotion energy distance improves for 54\% of books, and the two rating metrics for fewer than half, consistent with their unchanged averages. The long tails of the sentiment and emotion panels in percent come from books with small SFT distances; in absolute units these books change little. The human-review negative log-likelihood is slightly higher under SFT+ESPOT for almost every book. This is the small but consistent cost in human-text perplexity discussed in the main text.

\paragraph{Genre panels}
\Cref{fig:genre_comparison} reports relative changes. \Cref{tab:goodreads-genre-panels} gives the underlying energy distances, together with each panel's rating mix and review length. The panels differ in their absolute distances, so relative changes are the better basis for comparing genres. Poetry is the only panel where SFT is ahead under all three encoders.

\begin{table}[tbp]
\centering
\caption{Genre evaluation panels at $n=64$. Rating mix (low / neutral / high, \%) and median review length (Qwen2.5 tokens) describe the human reviews of each panel. The better of SFT and SFT+ESPOT is in bold. Panels are ordered as in \Cref{fig:genre_comparison}.}
\label{tab:goodreads-genre-panels}
\resizebox{\linewidth}{!}{%
\begin{tabular}{lrcrcccccc}
\toprule
 & & & & \multicolumn{2}{c}{Qwen} & \multicolumn{2}{c}{BGE-M3} & \multicolumn{2}{c}{E5} \\
\cmidrule(lr){5-6}\cmidrule(lr){7-8}\cmidrule(lr){9-10}
Panel & Books & Rating mix & Length & SFT & +ESPOT & SFT & +ESPOT & SFT & +ESPOT \\
\midrule
Stratified test panel & 200 & 10 / 22 / 68 & 81 & 0.0368 & \textbf{0.0327} & 0.0288 & \textbf{0.0264} & 0.0202 & \textbf{0.0186} \\
\midrule
History \& Biography & 200 & 9 / 21 / 70 & 82 & 0.0322 & \textbf{0.0277} & 0.0247 & \textbf{0.0220} & 0.0164 & \textbf{0.0147} \\
Romance & 200 & 8 / 16 / 76 & 91 & 0.0486 & \textbf{0.0426} & 0.0362 & \textbf{0.0329} & 0.0274 & \textbf{0.0252} \\
Mystery, Thriller \& Crime & 200 & 11 / 24 / 64 & 70 & 0.0319 & \textbf{0.0282} & 0.0250 & \textbf{0.0228} & 0.0171 & \textbf{0.0158} \\
Young Adult & 200 & 12 / 23 / 65 & 87 & 0.0354 & \textbf{0.0313} & 0.0281 & \textbf{0.0256} & 0.0204 & \textbf{0.0189} \\
Fantasy \& Paranormal & 200 & 11 / 22 / 68 & 84 & 0.0355 & \textbf{0.0320} & 0.0279 & \textbf{0.0258} & 0.0199 & \textbf{0.0185} \\
Children & 200 & 6 / 18 / 75 & 55 & 0.0292 & \textbf{0.0273} & 0.0243 & \textbf{0.0234} & 0.0158 & \textbf{0.0151} \\
Comics \& Graphic & 200 & 9 / 22 / 70 & 64 & 0.0334 & \textbf{0.0322} & 0.0272 & \textbf{0.0264} & 0.0186 & \textbf{0.0178} \\
Poetry & 123 & 9 / 18 / 73 & 61 & \textbf{0.0266} & 0.0272 & \textbf{0.0221} & 0.0234 & \textbf{0.0141} & 0.0145 \\
\bottomrule
\end{tabular}}
\end{table}

\subsubsection{Review budgets}\label{app:goodreads-addexp-budget}

\paragraph{All metrics at every budget}
\Cref{fig:complete-budget,fig:incomplete-budget} show only the text energy distances. \Cref{tab:goodreads-budget-complete,tab:goodreads-budget-incomplete} report every metric at every budget. In the complete condition, the advantage of SFT+ESPOT is concentrated at $n=32$ and $n=64$, as in \Cref{fig:complete-budget}; at $n\leq16$, SFT is ahead under E5 and on length, sentiment and emotion, which is the mixed picture at small budgets described in the main text. In the incomplete condition, SFT+ESPOT is ahead on the three text energy distances, sentiment and emotion from $n=8$ onward, and on length from $n=16$ onward. Because every training book keeps all 64 ratings in this condition, the rating metrics are nearly constant across budgets for both models. Human-text perplexity is slightly lower for SFT at every budget in both conditions.

\begin{table}[tbp]
\centering
\caption{Alignment with human reviews at every review budget, complete condition. Entries are means over the 10 replicates; the better of SFT and SFT+ESPOT at each budget is in bold. Lower values are better for every metric.}
\label{tab:goodreads-budget-complete}
\resizebox{\linewidth}{!}{%
\begin{tabular}{lcccccccccc}
\toprule
 & \multicolumn{2}{c}{$n=4$} & \multicolumn{2}{c}{$n=8$} & \multicolumn{2}{c}{$n=16$} & \multicolumn{2}{c}{$n=32$} & \multicolumn{2}{c}{$n=64$} \\
\cmidrule(lr){2-3}\cmidrule(lr){4-5}\cmidrule(lr){6-7}\cmidrule(lr){8-9}\cmidrule(lr){10-11}
Metric & SFT & +ESPOT & SFT & +ESPOT & SFT & +ESPOT & SFT & +ESPOT & SFT & +ESPOT \\
\midrule
\multicolumn{11}{l}{\textit{Text distribution}} \\
Qwen energy distance & 0.059 & \textbf{0.055} & \textbf{0.045} & 0.045 & 0.038 & \textbf{0.037} & 0.037 & \textbf{0.035} & 0.037 & \textbf{0.033} \\
BGE-M3 energy distance & 0.049 & \textbf{0.048} & \textbf{0.037} & 0.037 & 0.031 & \textbf{0.031} & 0.030 & \textbf{0.028} & 0.029 & \textbf{0.026} \\
E5 energy distance & \textbf{0.035} & 0.035 & \textbf{0.025} & 0.028 & \textbf{0.021} & 0.022 & 0.020 & \textbf{0.020} & 0.020 & \textbf{0.019} \\
Human-text perplexity & \textbf{15.79} & 15.85 & \textbf{15.39} & 15.48 & \textbf{15.03} & 15.10 & \textbf{14.80} & 14.86 & \textbf{14.67} & 14.70 \\
\addlinespace[3pt]
\multicolumn{11}{l}{\textit{Rating and length}} \\
Rating JS & 0.046 & \textbf{0.044} & 0.028 & \textbf{0.027} & \textbf{0.024} & 0.025 & \textbf{0.024} & 0.025 & \textbf{0.022} & 0.023 \\
Rating $W_1$ & 0.269 & \textbf{0.260} & 0.222 & \textbf{0.221} & \textbf{0.209} & 0.215 & \textbf{0.208} & 0.212 & \textbf{0.200} & 0.202 \\
Length $W_1$ & \textbf{46.7} & 49.7 & \textbf{36.5} & 43.7 & \textbf{31.7} & 37.6 & \textbf{32.1} & 33.6 & 33.1 & \textbf{31.4} \\
\addlinespace[3pt]
\multicolumn{11}{l}{\textit{Interpretable attributes}} \\
Sentiment energy distance & \textbf{0.046} & 0.053 & \textbf{0.033} & 0.040 & \textbf{0.034} & 0.036 & 0.029 & \textbf{0.027} & 0.025 & \textbf{0.023} \\
Sentiment $W_1$ & 0.347 & \textbf{0.346} & \textbf{0.297} & 0.304 & \textbf{0.284} & 0.286 & 0.267 & \textbf{0.264} & 0.254 & \textbf{0.250} \\
Emotion energy distance & \textbf{0.056} & 0.060 & \textbf{0.036} & 0.039 & \textbf{0.025} & 0.026 & \textbf{0.021} & 0.022 & \textbf{0.020} & 0.020 \\
Emotion $W_1$ & 0.024 & \textbf{0.024} & \textbf{0.022} & 0.022 & 0.021 & \textbf{0.020} & 0.020 & \textbf{0.020} & 0.020 & \textbf{0.020} \\
\bottomrule
\end{tabular}}
\end{table}

\begin{table}[tbp]
\centering
\caption{Alignment with human reviews at every review budget, incomplete condition (each training book also keeps the ratings of its remaining $64-n$ reviews). At $n=64$ the two conditions share the same models; see \Cref{tab:goodreads-budget-complete}. Entries are means over the 10 replicates; the better of SFT and SFT+ESPOT at each budget is in bold. Lower values are better for every metric.}
\label{tab:goodreads-budget-incomplete}
\resizebox{\linewidth}{!}{%
\begin{tabular}{lcccccccc}
\toprule
 & \multicolumn{2}{c}{$n=4$} & \multicolumn{2}{c}{$n=8$} & \multicolumn{2}{c}{$n=16$} & \multicolumn{2}{c}{$n=32$} \\
\cmidrule(lr){2-3}\cmidrule(lr){4-5}\cmidrule(lr){6-7}\cmidrule(lr){8-9}
Metric & SFT & +ESPOT & SFT & +ESPOT & SFT & +ESPOT & SFT & +ESPOT \\
\midrule
\multicolumn{9}{l}{\textit{Text distribution}} \\
Qwen energy distance & 0.0378 & \textbf{0.0375} & 0.0392 & \textbf{0.0358} & 0.0404 & \textbf{0.0346} & 0.0401 & \textbf{0.0335} \\
BGE-M3 energy distance & \textbf{0.0301} & 0.0303 & 0.0308 & \textbf{0.0290} & 0.0314 & \textbf{0.0280} & 0.0310 & \textbf{0.0271} \\
E5 energy distance & \textbf{0.0213} & 0.0228 & 0.0222 & \textbf{0.0213} & 0.0228 & \textbf{0.0204} & 0.0225 & \textbf{0.0195} \\
Human-text perplexity & \textbf{14.95} & 15.03 & \textbf{14.88} & 14.92 & \textbf{14.82} & 14.84 & \textbf{14.75} & 14.77 \\
\addlinespace[3pt]
\multicolumn{9}{l}{\textit{Rating and length}} \\
Rating JS & 0.0218 & \textbf{0.0216} & \textbf{0.0218} & 0.0220 & \textbf{0.0218} & 0.0223 & \textbf{0.0219} & 0.0223 \\
Rating $W_1$ & 0.199 & \textbf{0.198} & \textbf{0.198} & 0.200 & \textbf{0.198} & 0.202 & \textbf{0.199} & 0.201 \\
Length $W_1$ & \textbf{35.1} & 41.9 & \textbf{38.0} & 38.2 & 39.8 & \textbf{36.1} & 39.3 & \textbf{34.1} \\
\addlinespace[3pt]
\multicolumn{9}{l}{\textit{Interpretable attributes}} \\
Sentiment energy distance & \textbf{0.0297} & 0.0325 & 0.0296 & \textbf{0.0276} & 0.0295 & \textbf{0.0251} & 0.0275 & \textbf{0.0228} \\
Sentiment $W_1$ & \textbf{0.266} & 0.272 & 0.266 & \textbf{0.260} & 0.264 & \textbf{0.252} & 0.259 & \textbf{0.248} \\
Emotion energy distance & \textbf{0.0214} & 0.0229 & 0.0211 & \textbf{0.0210} & 0.0209 & \textbf{0.0206} & 0.0205 & \textbf{0.0196} \\
Emotion $W_1$ & 0.0201 & 0.0201 & 0.0201 & \textbf{0.0198} & 0.0201 & \textbf{0.0197} & 0.0200 & \textbf{0.0195} \\
\bottomrule
\end{tabular}}
\end{table}




\end{document}